\documentclass[final,3p,times]{elsarticle}

\usepackage{geometry}
\usepackage{graphicx}
\usepackage{amssymb}
\usepackage{booktabs}

\usepackage{caption}
\usepackage{subcaption}
\usepackage{lineno}
\usepackage{array}
\usepackage{float}
\usepackage{tcolorbox}
\usepackage{amsmath,amsthm}
\usepackage{mathrsfs}
\usepackage[colorlinks=true, allcolors=blue]{hyperref}
\usepackage[nodots]{numcompress}
\usepackage{arydshln}

\usepackage{multirow}

\usepackage[ruled,vlined,linesnumbered]{algorithm2e}
\usepackage{amsmath}

\usepackage{siunitx}
\usepackage{xcolor}

\newcommand{\padval}[1]{\color{black!35}#1}

\biboptions{sort&compress}
\graphicspath{{Figures/}}

\theoremstyle{remark}

\journal{}

\makeatletter
\def\ps@pprintTitle{%
  \let\@oddhead\@empty
  \let\@evenhead\@empty
  \def\@oddfoot{\footnotesize\itshape
    \hfill}%
  \let\@evenfoot\@oddfoot}
\makeatother

\begin{document}
\begin{frontmatter}

\title{Generative Multi-Objective Inverse Design of Thin-Walled Structures}

\author[label1]{Yijing Zhou}
\author[label1,label2]{Jasmin Jelovica\corref{cor1}}
\ead{jjelovica@mech.ubc.ca}
\date{}
\address[label1]{Department of Mechanical Engineering, The University of British Columbia, Vancouver, Canada}
\address[label2]{Department of Civil Engineering, The University of British Columbia, Vancouver, Canada}

\cortext[cor1]{Corresponding author}

\begin{abstract}

Generative modeling offers considerable promise for inverse design, but its application to engineering structures, particularly simultaneous control of multiple design objectives, remains insufficiently explored in the literature. Within this context, rigorous and systematic comparisons among generative and deterministic modeling approaches are also limited. In this work, we propose a generative multi-objective inverse design framework for thin-walled engineering structures based on flow matching with a component-token transformer backbone. Conditioned on multiple structural performance objectives and loading information, the framework generates diverse candidate designs. Independent high-fidelity evaluations demonstrate that flow matching substantially outperforms diffusion and deterministic regression in inverse design mapping, especially at low sampling-step counts. The framework further incorporates a forward deterministic model as a data augmentation tool, markedly improving model performance in data-scarce regimes commonly encountered in engineering practice. The forward model also serves as an evaluator for candidate screening and objective-weighted inverse design, allowing flexible prioritization of individual objectives.

\end{abstract}


\end{frontmatter}



\section{Introduction}\label{sec:Introduction}

Thin-walled structures are widely used in engineering, commonly found in aircraft wings and fuselages \cite{avni2024adaptive}, ship hulls and offshore platforms \cite{putranto2021ultimate, putranto2022ultimate}, bridges, and numerous other applications \cite{jelovica2013load, jelovica2016eigenfrequency}. Traditional forward engineering structural design typically follows a time-consuming iterative process, in which simulation-driven design requires repeated, computationally expensive numerical analyses and successive design modifications based on their outcomes. Moreover, initial designs often rely heavily on engineering experience rather than systematic analytical approaches, potentially overlooking high-performing configurations at an early stage. Making the right decisions early is important for the entire design process. Owing to considerations of computational cost and practical feasibility, simplified structures, such as uniformly stiffened panels, are widely adopted in engineering applications. Engineers typically adjust only a limited number of design variables, while loading conditions are also substantially simplified. However, such uniform configurations may be far from optimal under realistic engineering conditions, potentially resulting in excessive material consumption and unnecessary structural mass.

In recent years, researchers have increasingly leveraged advances in machine learning (ML) to reduce the computational cost of numerical simulations \cite{bishara2023state, fish2021mesoscopic}. Various deep learning architectures have been explored for surrogate modeling in computational mechanics. 
Recurrent neural networks (RNNs), including long short-term memory (LSTM) and gated recurrent unit (GRU) variants, are suited to sequence processing and have long been applied to constitutive modeling \cite{mozaffar2019deep, zhou2025machine, bonatti2022importance}, multiscale simulation \cite{WU2020113234, ghavamian2019accelerating}, and reduced-order homogenization \cite{fish2023data}. More recently, transformers \cite{vaswani2017attention, dosovitskiy2020image}, leveraging attention mechanisms to capture long-range interactions across temporal and spatial dimensions, have been explored for surrogate modeling \cite{zhou2026vision, zhongbo2024pre} and spatiotemporal field prediction \cite{buehler2022fieldperceiver, budnick2025u}. 
In parallel, convolutional neural networks (CNNs), originally developed for computer vision tasks, have also been widely applied to engineering problems, including the prediction of stress distributions in composites \cite{BHADURI2022109879, gupta2023accelerated}, effective material properties \cite{yang2019using, mianroodi2022lossless}, computational homogenization \cite{rao2020three, peng2022ph}, deformation prediction \cite{ibragimova2022convolutional}, and topology optimization \cite{yan2025kato}. Collectively, these architectures demonstrate the potential of ML-based approaches to reduce computational costs. 

However, these ML-based simulation approaches accelerate forward evaluations within the design iteration process, without fundamentally addressing the iterative design procedures and reliance on experience-driven initial designs. Recent advances in generative AI, including diffusion models \cite{NEURIPS2020_4c5bcfec, song2021scorebased, peebles2023scalable} and generative adversarial networks \cite{goodfellow2020generative}, have opened new possibilities for directly modeling the inverse design mapping from desired performance objectives to configurations. Generative models are particularly well suited to inverse processes because they can capture the inherently one-to-many mapping (see Section~\ref{subsec:Flow} for further details). In engineering, generative approaches have made promising advances in the design of shell-based \cite{zheng2026algebraic}, truss-based \cite{bastek2022inverting}, and information \cite{hou2026generative} metamaterials, as well as in novel material discovery \cite{lee2021fast, fuhr2022deep, bastek2023inverse}. Diffusion models have also been explored for the design of aircraft airfoils \cite{wei2026aerodynamic}, shear wall layout \cite{zhou2024structdiffusion}, and structural components \cite{herron2024latent}. Furthermore, diffusion-based frameworks have been integrated with language models to enable microstructure design guided by natural language instructions \cite{kartashov2025large}. These studies provide preliminary evidence of their ability to capture complex mappings from target properties to structural configurations. Beyond engineering applications, such techniques have also been successfully applied to protein structure design \cite{watson2023novo, ingraham2023illuminating}, drug molecule discovery \cite{xu2025generative}, and antibody design \cite{swanson2024generative}. 

Although existing studies have demonstrated the potential of generative AI for engineering design, several important limitations remain. First, previous research has predominantly focused on diffusion models, whereas flow matching \cite{lipman2023flow, lipman2024flow} has gained increasing prominence following its remarkable success in image and video synthesis. Studies have shown that flow matching can generate high-quality samples with substantially fewer sampling steps \cite{JMLR:v26:23-1605, liu2023flow, tong2024improving} than diffusion models, motivating its exploration for engineering inverse design as well as rigorous and systematic comparisons between these approaches. Second, conventional pixel-based \cite{bastek2023inverse}, voxel-based \cite{herron2024latent}, and octree-based representations struggle to efficiently represent such thin-walled structures due to the large disparity between their wall thicknesses and overall dimensions. Moreover, the inverse design of real-life engineering structures, such as stiffened panels, remains underexplored. Third, industrial applications frequently face severe data scarcity, yet the extent to which limited training data degrades generative model performance, and how to improve design accuracy under constrained data budgets, remain poorly understood. Finally, systematic strategies for efficient screening of generated design candidates, along with evaluations of their effectiveness and performance, remain insufficiently investigated.

To address these gaps in the literature, we propose a generation-and-screening multi-objective inverse design framework based on flow matching and demonstrate its substantial advantages over diffusion-based approaches through high-fidelity numerical validation. Our results further establish the superiority of generative models over deterministic regression approaches for inverse design tasks. We develop a component-token transformer backbone and an associated representation scheme to efficiently generate nonuniform designs with a variable number of components, each possessing distinct geometric parameters. Building upon the same architecture, we train a highly accurate forward surrogate model for candidate screening, which also enables objective-weighted selection to improve design accuracy with respect to one or multiple objectives. Meanwhile, we leverage the surrogate model for data augmentation, substantially reducing design errors when only 10\% of the original high-fidelity dataset is available and achieving accuracy comparable to that obtained with the full dataset using only 20\% of the original data.

\section{Methodology}\label{sec:Methodology}

\subsection{Framework overview and problem statement}
\vspace{0.5\baselineskip}

\begin{figure}[htp]
    \centering
    \includegraphics[width=\linewidth]{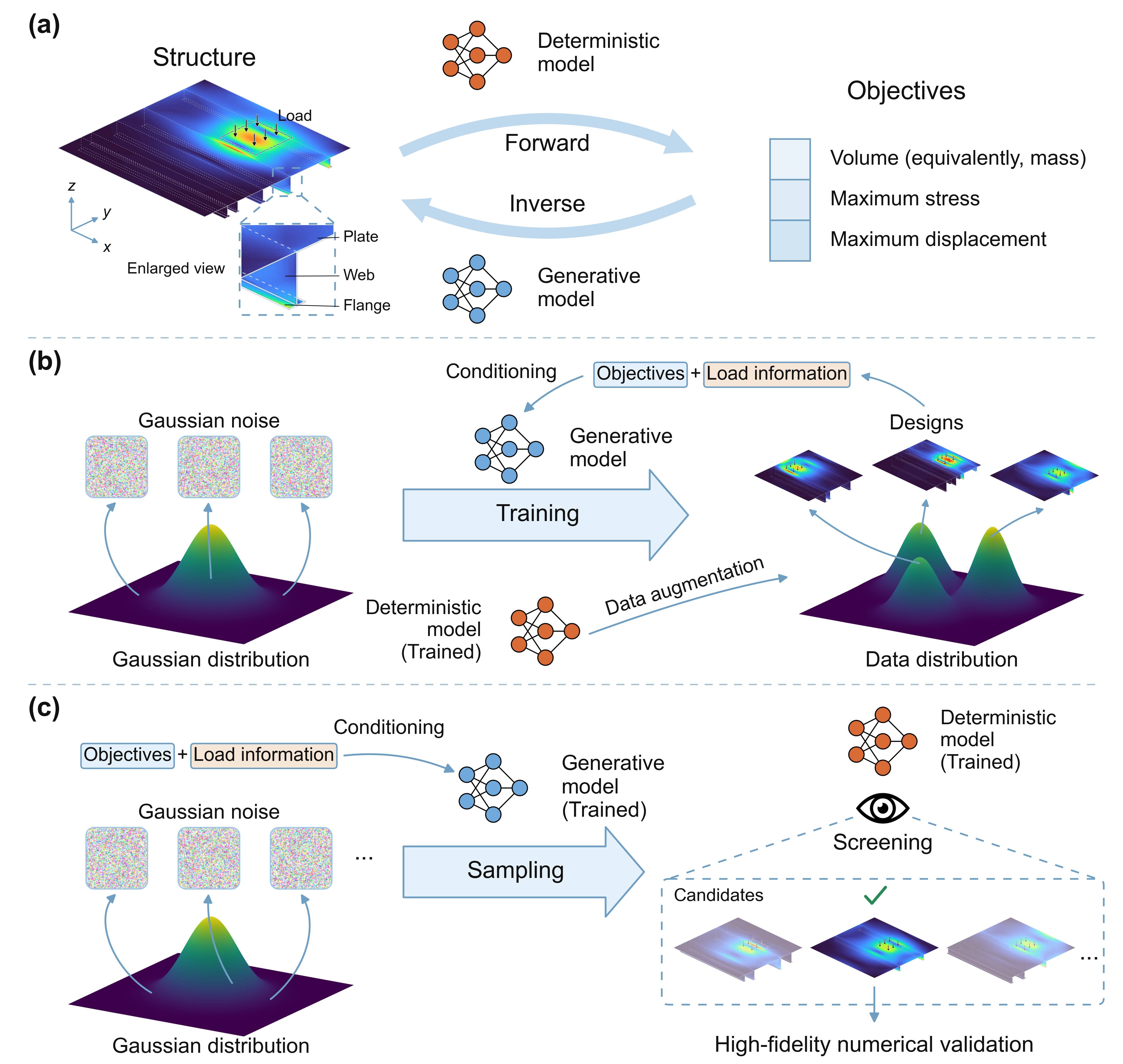}
    \caption{\textbf{Overview of the proposed flow matching-based generative design framework.} \textbf{a.} Forward and inverse mappings between structural geometry and performance objectives, comprising volume, maximum stress, and maximum displacement. The enlarged view identifies the plate, web, and flange. \textbf{b.} Conditional flow matching learns a transformation from Gaussian noise to the design distribution, conditioned on target objectives and load information. A trained forward surrogate labels additional geometries for data augmentation. \textbf{c.} Multiple noise samples produce candidate designs under prescribed conditions. The trained forward surrogate supports candidate screening, followed by high-fidelity numerical validation of the selected designs.}
    \label{fig:Overview}
\end{figure}

Engineering structural design involves two complementary processes: a forward process that evaluates the performance of a given structure and load, and an inverse process that determines structural configurations based on desired performance targets. The proposed framework comprises a deterministic model for the forward mapping and a conditional generative model based on flow matching for the inverse mapping (Fig.~\hyperref[fig:Overview]{\ref*{fig:Overview}a}). For comparative experiments, the inverse model based on flow matching is replaced with either a diffusion model or a deterministic regression model. In this work, the design objectives include material volume, maximum von Mises stress, and maximum displacement, which are key considerations in structural design. For a fixed material density, volume directly determines structural mass. Meanwhile, structural performance also depends on the specific applied load conditions. In the forward process, these conditions are directly imposed in finite element simulations or surrogate models, whereas in inverse design, they are incorporated into the generative model as conditioning inputs alongside the target design objectives (Fig.~\hyperref[fig:Overview]{\ref*{fig:Overview}b} and Fig.~\hyperref[fig:Overview]{\ref*{fig:Overview}c}).

During training (Fig.~\hyperref[fig:Overview]{\ref*{fig:Overview}b}), conditional flow matching learns a time-dependent velocity field that transports a standard Gaussian distribution toward the conditional distribution of structural designs. Training uses linear interpolation between Gaussian samples and standardized design vectors, with their differences defining the target velocities (see Section~\ref{subsec:Flow} for further details). The objectives and load information condition the learned transformation. To augment the training data in data-scarce settings, a forward surrogate model trained on limited high-fidelity data is used to predict stress and displacement for additional sampled geometries, while volume is calculated analytically. This strategy is motivated by the single-valued nature of the forward mapping, which may be easier to learn from comparable amounts of data than the inherently one-to-many inverse mapping, as indirectly supported by our experimental results. These synthetic observations supplement the high-fidelity data, improving generative learning in data-scarce regimes commonly encountered in engineering practice.

For design generation (Fig.~\hyperref[fig:Overview]{\ref*{fig:Overview}c}), multiple Gaussian inputs are independently sampled and transformed into candidate designs by integrating the learned velocity field under the prescribed conditions. Geometric validity checks exclude inadmissible candidates before forward surrogate-assisted screening. For each valid candidate, analytical volume and surrogate-predicted stress and displacement are compared with their target values. Candidates are ranked using a weighted sum of absolute relative errors, enabling the screening priorities to reflect the relative importance of individual objectives. The selected designs subsequently undergo high-fidelity finite element analysis to verify their structural responses and assess agreement with the prescribed targets.

In this work, we investigate two design cases: Case 1 considers nonuniform stiffeners under randomized localized loading, whereas Case 2 considers uniform stiffeners under randomized uniform loading. Case 1 features a large and complex design space, allowing detailed customization of individual structural components. The structure consists of a main plate with variable thickness and a variable number of perpendicularly attached stiffeners, whose positions vary along the y-direction in Fig.~\hyperref[fig:Overview]{\ref*{fig:Overview}a} and whose longitudinal axes are oriented perpendicular to this direction. Each stiffener consists of a web and a flange, both independently parameterized by their respective thicknesses and heights (or widths), with the flange connected perpendicularly to the web along the flange's centerline. The main plate is subjected to a downward (negative z-direction in Fig.~\hyperref[fig:Overview]{\ref*{fig:Overview}a}) uniformly distributed load applied over a square region, with the loading location varying across different conditions. This case is designed to evaluate the model's ability to capture complex spatial relationships among structural geometry, loading conditions, and mechanical responses.

Case 2 adopts a simplified design space compared with Case 1, which more closely reflects conventional design practices and assumptions in industrial applications. The structure consists of a main plate with variable thickness and a variable number of perpendicularly attached stiffeners, which are evenly spaced along the y-axis shown in Fig.~\hyperref[fig:Overview]{\ref*{fig:Overview}a}. The heights and thicknesses of the web and flange remain independent design variables but are shared across all stiffeners, resulting in identical stiffener geometries within each design. The entire main plate is subjected to a downward uniformly distributed load with variable magnitude across different samples. This case provides a more representative benchmark for evaluating the framework's applicability to conventional engineering design scenarios. (See details in Section~\ref{sec:Implementation})

\subsection{Flow matching and generative modeling}\label{subsec:Flow}
\vspace{0.5\baselineskip}

Flow matching (FM) \cite{lipman2023flow, lipman2024flow} is a continuous-time generative modeling method that learns a velocity field to transport a simple source probability distribution into a target data distribution. Rather than directly learning the target distribution, FM constructs a continuous probability path connecting the two distributions and trains a neural network to approximate the corresponding transport velocity. In conditional generative modeling, this transformation additionally depends on prescribed conditioning information.

Let $\mathbf{x}_0 \sim p_0(\mathbf{x})=\mathcal{N}(\mathbf{0},\mathbf{I})$ denote a sample from the standard Gaussian source distribution, and let $\mathbf{x}_1 \sim p_{\mathrm{data}}(\mathbf{x}\mid\mathbf{c})$ denote a target design sample, where $\mathbf{c}$ contains the prescribed design objectives and loading conditions. The source and target samples are drawn independently for a given condition. A linear interpolation path is defined as

\begin{equation}
    \mathbf{x}_t =
    (1-t)\mathbf{x}_0+t\mathbf{x}_1,
    \qquad t\in[0,1],
\end{equation}

where $t$ is a continuous time variable. The resulting intermediate distribution $p_t(\mathbf{x}\mid\mathbf{c})$ evolves from the Gaussian source distribution at $t=0$ to the conditional data distribution at $t=1$.

The evolution of this probability distribution is governed by a time-dependent velocity field $\mathbf{u}_t(\mathbf{x},\mathbf{c})$, which satisfies the continuity equation \cite{lipman2024flow}:

\begin{equation}
    \frac{\partial p_t(\mathbf{x}\mid\mathbf{c})}{\partial t}
    +
    \nabla_{\mathbf{x}}\cdot
    \left[
        p_t(\mathbf{x}\mid\mathbf{c})
        \mathbf{u}_t(\mathbf{x},\mathbf{c})
    \right]
    =0.
\end{equation}

For the linear interpolation path, the velocity associated with each sampled pair is

\begin{equation}
    \frac{d\mathbf{x}_t}{dt}
    =
    \mathbf{x}_1-\mathbf{x}_0.
\end{equation}

However, different sampled pairs may pass through the same intermediate state with different velocities. The marginal velocity field transporting the overall probability distribution is therefore given by the conditional expectation

\begin{equation}
    \mathbf{u}_t(\mathbf{x},\mathbf{c})
    =
    \mathbb{E}
    \left[
        \mathbf{x}_1-\mathbf{x}_0
        \mid
        \mathbf{x}_t=\mathbf{x},\mathbf{c}
    \right].
\end{equation}

A neural network $\mathbf{v}_{\theta}(\mathbf{x},t,\mathbf{c})$ is introduced to approximate this marginal velocity field. The ideal flow matching objective is formulated as

\begin{equation}
    \mathcal{L}_{\mathrm{FM}}(\theta)
    =
    \mathbb{E}_{t,\mathbf{c},\mathbf{x}_t}
    \left[
        \left\|
        \mathbf{v}_{\theta}(\mathbf{x}_t,t,\mathbf{c})
        -
        \mathbf{u}_t(\mathbf{x}_t,\mathbf{c})
        \right\|_2^2
    \right].
\end{equation}

where $\mathbf{x}_t$ follows the marginal distribution $p_t(\mathbf{x}\mid\mathbf{c})$ induced by the interpolation paths. Direct evaluation of this objective is generally intractable because the marginal velocity field requires computing the conditional expectation of the velocities of all possible sample pairs given each intermediate state. Conditional flow matching (CFM) addresses this difficulty by using the analytically available velocity of each sampled interpolation path as the training target:

\begin{equation}
    \mathcal{L}_{\mathrm{CFM}}(\theta)
    =
    \mathbb{E}_{t,\mathbf{c},\mathbf{x}_0,\mathbf{x}_1}
    \left[
        \left\|
        \mathbf{v}_{\theta}(\mathbf{x}_t,t,\mathbf{c})
        -
        (\mathbf{x}_1-\mathbf{x}_0)
        \right\|_2^2
    \right],
\end{equation}

where $t\sim\mathcal{U}(0,1)$. Importantly, the FM and CFM objectives differ only by a term independent of the network parameters:

\begin{equation}
\begin{aligned}
    \mathcal{L}_{\mathrm{CFM}}(\theta)
    &=
    \mathcal{L}_{\mathrm{FM}}(\theta)
    + C 
    +
    \underbrace{
    2\mathbb{E}
    \left[
    \left(
    \mathbf{v}_{\theta}(\mathbf{x}_t,t,\mathbf{c})
    -
    \mathbf{u}_t(\mathbf{x}_t,\mathbf{c})
    \right)^{\top}
    \left(
    \mathbf{u}_t(\mathbf{x}_t,\mathbf{c})
    -
    (\mathbf{x}_1-\mathbf{x}_0)
    \right)
    \right]
    }_{=0},\\
    C
    &=
    \mathbb{E}
    \left[
    \left\|
    (\mathbf{x}_1-\mathbf{x}_0)
    -
    \mathbf{u}_t(\mathbf{x}_t,\mathbf{c})
    \right\|_2^2
    \right].
\end{aligned}
\end{equation}

Consequently, their gradients with respect to the model parameters are identical \cite{lipman2023flow}:

\begin{equation}
    \nabla_{\theta}\mathcal{L}_{\mathrm{FM}}(\theta)
    =
    \nabla_{\theta}\mathcal{L}_{\mathrm{CFM}}(\theta).
\end{equation}

This equivalence allows the marginal transport velocity to be learned through simple regression on sampled interpolation pairs, without explicitly computing the intractable marginal velocity field.

After training, new samples are generated by integrating the learned ordinary differential equation (ODE):

\begin{equation}
    \frac{d\mathbf{x}_t}{dt}
    =
    \mathbf{v}_{\theta}(\mathbf{x}_t,t,\mathbf{c}),
    \qquad
    \mathbf{x}_{t=0}
    \sim\mathcal{N}(\mathbf{0},\mathbf{I}).
    \label{eq:ODE}
\end{equation}

For example, using explicit Euler integration with $N$ uniform sampling steps gives

\begin{equation}
    \mathbf{x}_{k+1}
    =
    \mathbf{x}_k
    +
    \frac{1}{N}
    \mathbf{v}_{\theta}
    \left(
        \mathbf{x}_k,\frac{k}{N},\mathbf{c}
    \right),
    \qquad k=0,\ldots,N-1.
\end{equation}

The final state $\mathbf{x}_N$ represents a generated design candidate conditioned on the prescribed objectives and loading conditions. Different Gaussian initializations allow diverse designs to be generated under identical conditions.

Regarding sampling efficiency, a key potential advantage of flow matching arises from the geometry of its learned transport trajectories \cite{lipman2023flow, JMLR:v26:23-1605}. By employing linear interpolation between source and target samples during training, flow matching can encourage relatively direct and smooth transport trajectories. Although the learned sampling trajectories are not necessarily straight, they may exhibit lower curvature than those produced by diffusion samplers, potentially making them easier to integrate numerically. Such trajectories, when accompanied by sufficiently smooth velocity dynamics, can be approximated with larger time steps while maintaining low integration errors. In contrast, conventional diffusion sampling progressively removes noise across multiple noise levels, and its reverse dynamics may require finer discretization to maintain accuracy. Consequently, flow matching can achieve comparable or superior generation quality with substantially fewer sampling steps. (See details in Section~\ref{subsec:Overall_performance})

Meanwhile, the inverse design problem is inherently one-to-many, as multiple distinct structural configurations can satisfy the same mechanical performance. A deterministic regression model produces only one output for each condition. Under a mean squared error (MSE) training objective, its theoretically optimal prediction corresponds to the conditional average of the design distribution:

\begin{equation}
    {\mathbf{x}}_{\mathrm{det}}(\mathbf{c})
    =
    \int \mathbf{x}\,
    p_{\mathrm{data}}(\mathbf{x}\mid\mathbf{c})
    \,d\mathbf{x},
\end{equation}

where $\mathbf{x}$ denotes a possible design vector and $\mathbf{c}$ represents the prescribed conditions. This integral averages possible designs according to their probabilities. When multiple distinct design configurations exist, their average may not represent a feasible design or satisfy the prescribed objectives.

In contrast, conditional flow matching learns to transport Gaussian noise toward the conditional design distribution:

\begin{equation}
    \mathbf{x}_{\mathrm{gen}}(\mathbf{c})=T_{\theta}(\mathbf{x}_0,\mathbf{c}),
\end{equation}

where $T_{\theta}$ denotes the transformation obtained by integrating the learned velocity field from $t=0$ to $t=1$. Rather than being restricted to a single averaged prediction, the generative model can approximate multiple possible solutions by generating distinct designs from different Gaussian inputs under identical conditions.

\subsection{Component-token transformer backbone}
\vspace{0.5\baselineskip}

\begin{figure}[htp]
    \centering
    \includegraphics[width=\linewidth]{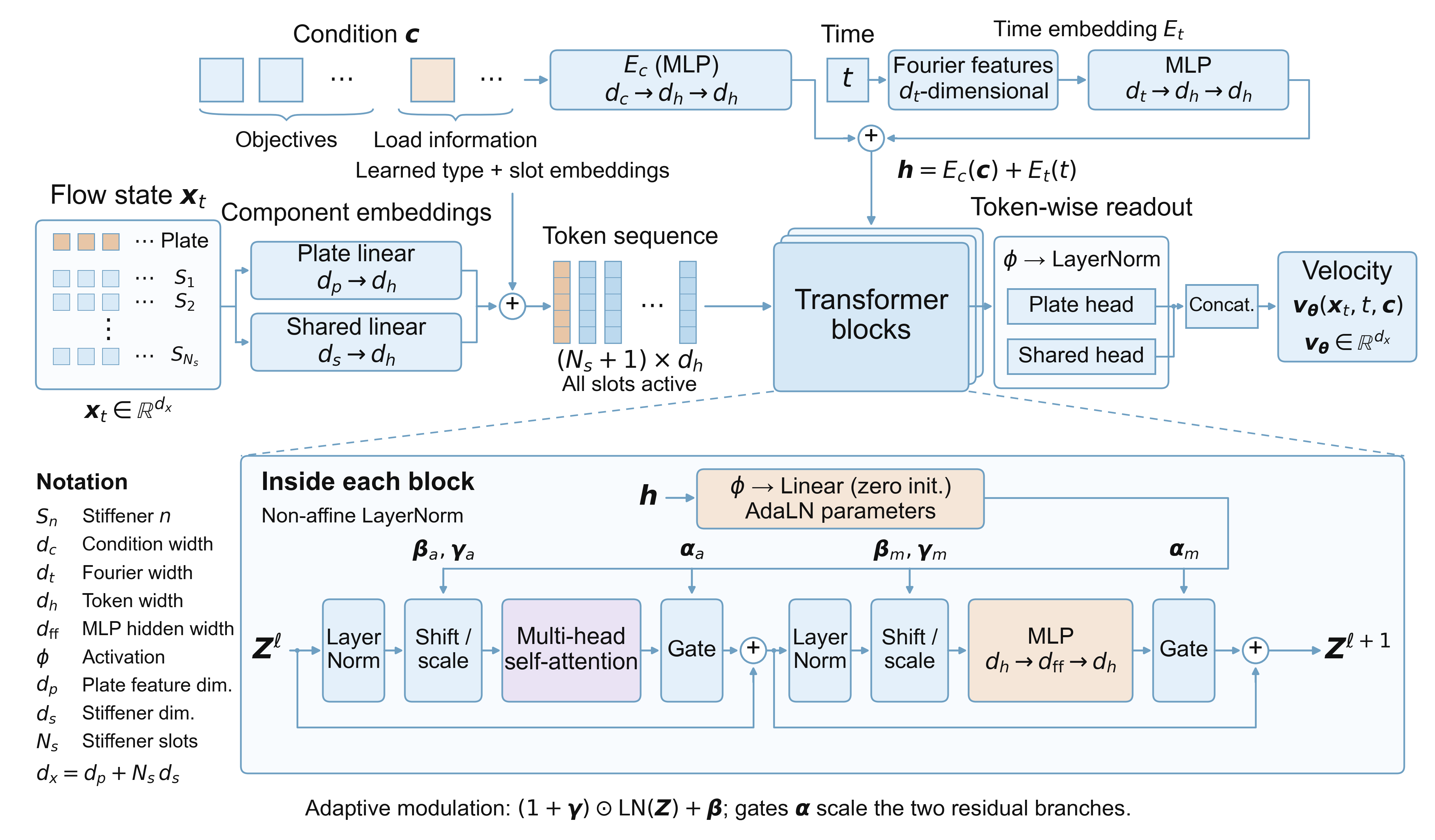}
    \caption{\textbf{Component-token transformer backbone.} Plate and stiffener features are encoded as component tokens with learned type and slot embeddings. Combined condition and time embeddings modulate self-attention and feed-forward residual branches through adaptive layer normalization. The expanded block illustrates the shift, scale, gating, and residual operations.}
    \label{fig:Flow_Transformer}
\end{figure}

To capture the effects of variations in individual stiffener geometries and their spatial arrangements on structural performance, we develop a component-token transformer (Fig.~\ref{fig:Flow_Transformer}) as the backbone of the generative models. Our experiments demonstrate that employing the component-token transformer as the flow matching backbone in Case 1 substantially reduces design errors compared with a residual MLP backbone under identical evaluation conditions. For Case 2, where all stiffeners share identical geometric parameters and are evenly spaced, we instead employ a residual MLP backbone, with the number of stiffeners explicitly included as a design variable.

Following the plate–web–flange decomposition illustrated in Fig.~\hyperref[fig:Overview]{\ref*{fig:Overview}a}, the structural design is represented by a plate component and a set of stiffener slots. Each slot groups the transverse position, web dimensions, and flange dimensions of one stiffener. The available number of slots is specified according to the maximum stiffener count considered in the design space. Active stiffeners are ordered by transverse position, while unused slots are zero-padded. This provides a fixed-length representation for structures with different numbers of stiffeners, with component count encoded implicitly through the active-slot and padding pattern rather than a separate count variable. This representation is highly efficient, as the large disparity between wall thicknesses and overall structural dimensions makes thin-walled structures difficult to represent using octree- or voxel-based approaches.

The component-token transformer in Fig.~\ref{fig:Flow_Transformer} maps the plate and stiffener features into a common embedding space using a plate-specific projection and a shared stiffener projection. Learned type embeddings distinguish component categories, while slot embeddings distinguish their ordered positions. Self-attention then exchanges information among components to capture their coupled structural behavior. The objectives and load information are encoded jointly as a global condition.

Within block $\ell$, an activation followed by a zero-initialized linear projection maps $\mathbf{h}$ to shift, scale, and gate vectors for the attention and feed-forward branches \cite{peebles2023scalable}. Define
\begin{equation}
    \mathcal{M}_r^\ell(\mathbf{A}) =
    (\mathbf{1}+\boldsymbol{\gamma}_r^\ell)
    \odot \mathrm{LN}_r(\mathbf{A})
    + \boldsymbol{\beta}_r^\ell,
    \qquad r\in\{a,m\},
\end{equation}
where $\odot$ denotes element-wise multiplication. The non-affine normalization is applied token-wise, and modulation vectors are broadcast across tokens. The residual updates are
\begin{equation}
\begin{aligned}
    \mathbf{U}^\ell
    &= \mathbf{Z}^\ell
    + \boldsymbol{\alpha}_a^\ell
    \odot \mathrm{MHSA}_\ell
    \left(
        \mathcal{M}_a^\ell(\mathbf{Z}^\ell)
    \right), \\
    \mathbf{Z}^{\ell+1}
    &= \mathbf{U}^\ell
    + \boldsymbol{\alpha}_m^\ell
    \odot \mathrm{MLP}_\ell
    \left(
        \mathcal{M}_m^\ell(\mathbf{U}^\ell)
    \right).
\end{aligned}
\end{equation}

Importantly, all available stiffener slots remain active during continuous generation. Although unused slots are zero-padded in completed training designs, the corresponding intermediate flow states generally contain nonzero values, and the final stiffener count is not known in advance. No count-dependent attention mask is therefore imposed during generation. A plate-specific output head and a shared stiffener output head predict the component velocities, which are concatenated in the original design-coordinate order. Sharing the stiffener projection and readout weights preserves a common treatment of stiffener features while allowing their individual geometries to differ.

The component-token transformer offers a promising basis for extending generative inverse design to other structures composed of interacting components. Potential applications include cylindrical shells reinforced by stringers and rings, as well as steel decks that comprise plates, longitudinal ribs, and transverse beams. By adapting the component representations and conditioning variables, the framework could accommodate different structural configurations, loading scenarios, and performance objectives.

\subsection{Forward surrogate models}
\vspace{0.5\baselineskip}

\begin{figure}[htp]
    \centering
    \includegraphics[width=\linewidth]{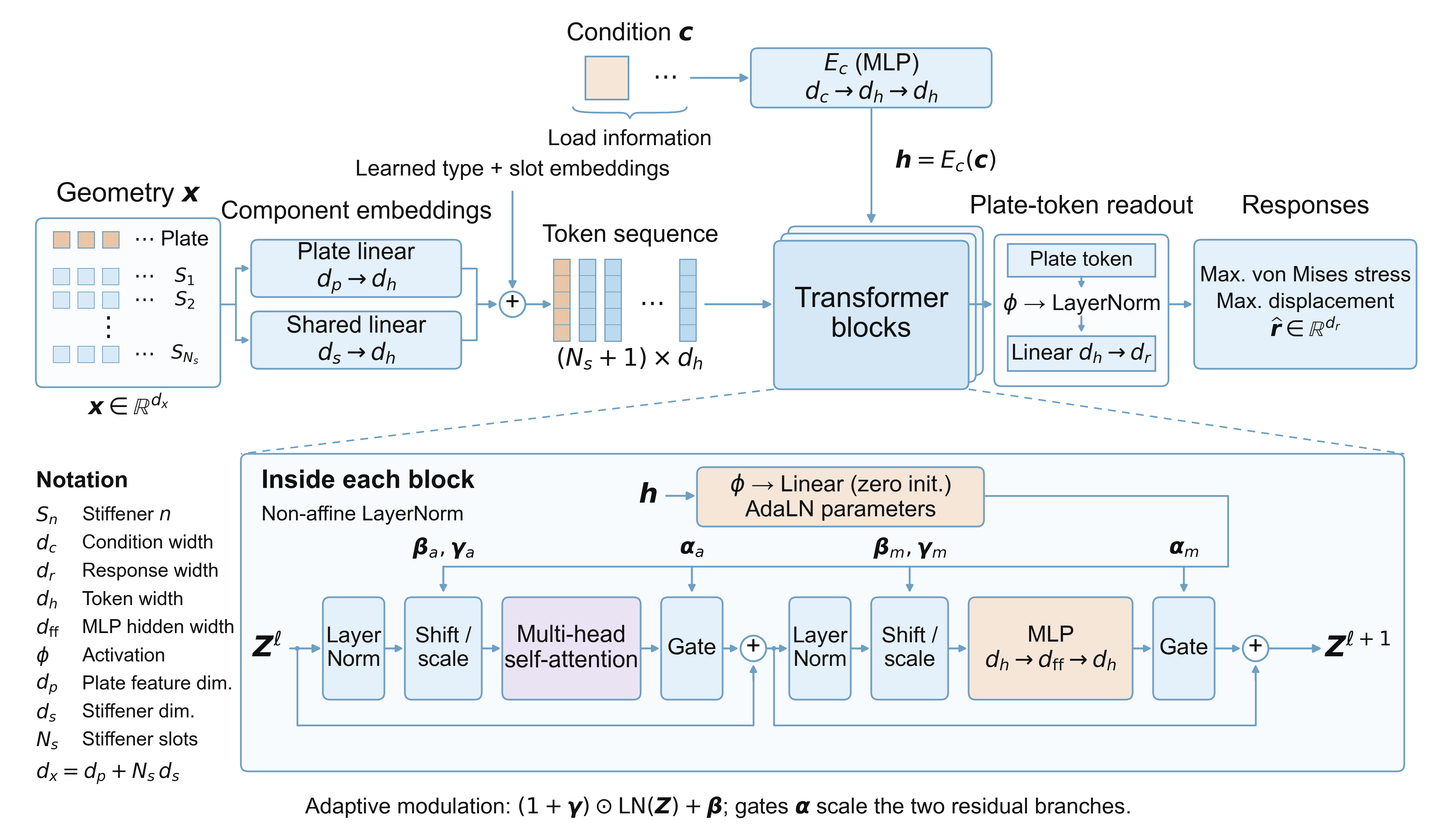}
    \caption{\textbf{Forward component-token transformer.} The forward surrogate network adopts an architecture similar to that illustrated in Figure~\ref{fig:Flow_Transformer}, with modifications primarily to the conditioning mechanism and input–output configuration to accommodate the forward prediction task.}
    \label{fig:Forward_Component_Token_Transformer}
\end{figure}

Forward surrogate models play a crucial role in the proposed framework by synthesizing additional training data for dataset augmentation under data-scarce conditions and enabling rapid screening of candidates generated by the generative model. Figure~\ref{fig:Forward_Component_Token_Transformer} illustrates the architecture of the component-token transformer employed for forward surrogate prediction.

The deterministic forward model adapts the generative component-token transformer by removing the target objectives from the conditioning input, eliminating the separate time embedding, and retaining only the load information as condition. It also masks unused stiffener slots in self-attention and replaces the token-wise velocity heads with a regression head that reads out stress and displacement from the first token. The model projects the plate and stiffener geometry into tokens using a plate-specific projection and a shared stiffener projection, then adds learned component-type and slot embeddings. The architecture of the transformer blocks is similar to that illustrated in Figure~\ref{fig:Flow_Transformer}. An MLP encodes the load information, and the resulting embedding modulates the attention and feed-forward branches of each transformer block through adaptive layer normalization. Multihead self-attention allows the plate token to aggregate information from the active stiffeners. The output representation is then mapped to the maximum von Mises stress and maximum displacement magnitude. Structure volume is computed analytically from the input geometry.

The residual MLP employed in the generative model can be adapted for the forward regression task through minor modifications analogous to those described above, which are therefore not repeated here. Both the component-token transformer and residual MLP for forward deterministic modeling undergo independent hyperparameter tuning, with the resulting configurations having parameter counts of the same order of magnitude.

\subsection{Forward surrogate-assisted data augmentation}
\vspace{0.5\baselineskip}

Algorithm~\ref{alg:surrogate_augmentation} summarizes the forward surrogate-assisted data augmentation procedure employed to improve the performance of the inverse generative model under limited high-fidelity training data. First, a deterministic forward surrogate is trained using the available high-fidelity simulation data to predict the maximum von Mises stress and displacement from structural design parameters and loading conditions. The trained surrogate is then used to generate response labels for the additional feasible designs sampled using the same data-generation procedure. Material volume is calculated analytically from the geometric parameters. These surrogate-labeled samples are subsequently combined with the original high-fidelity training samples to construct an augmented dataset for training the inverse generative model. This approach substantially expands the available training data without requiring additional high-fidelity finite element simulations, thereby improving data efficiency.

\begin{algorithm}[htbp]
\caption{Forward surrogate-assisted data augmentation}
\label{alg:surrogate_augmentation}

\KwIn{
High-fidelity training dataset $\mathcal{D}_{\mathrm{HF}}$;
remaining training design--load pairs $\mathcal{P}_{\mathrm{train}}$;
number of synthetic samples $N_{\mathrm{syn}}$
}
\KwOut{
Augmented dataset $\mathcal{D}_{\mathrm{aug}}$;
trained inverse generative model $G_{\theta}$;
trained forward deterministic model $F_{\phi}$
}
\BlankLine

Train the forward surrogate $F_{\phi}$ on
$\mathcal{D}_{\mathrm{HF}}$\;

Freeze the trained forward surrogate $F_{\phi}$\;

Generate $N_{\mathrm{syn}}$ feasible designs $\mathbf{x}$ and load information $\boldsymbol{\ell}$ pairs
$\mathcal{P}_{\mathrm{syn}}$ using the original sampling procedure\;

$\mathcal{D}_{\mathrm{syn}} \gets \varnothing$\;

\For{$(\mathbf{x},\boldsymbol{\ell}) \in
\mathcal{P}_{\mathrm{syn}}$}{

    $(\widehat{\sigma}_{\max},
    \widehat{u}_{\max}) \gets
    F_{\phi}(\mathbf{x},\boldsymbol{\ell})$\;

    $V \gets V(\mathbf{x})$
    \tcp*[r]{Analytical calculation}

    $\widehat{\mathbf{c}} \gets
    (V,\widehat{\sigma}_{\max},
    \widehat{u}_{\max},\boldsymbol{\ell})$\;

    $\mathcal{D}_{\mathrm{syn}} \gets
    \mathcal{D}_{\mathrm{syn}}
    \uplus \{(\mathbf{x},\widehat{\mathbf{c}})\}$\;
}

$\mathcal{D}_{\mathrm{aug}} \gets
\mathcal{D}_{\mathrm{HF}}
\uplus \mathcal{D}_{\mathrm{syn}}$\;

Train the inverse generative model $G_{\theta}$
on $\mathcal{D}_{\mathrm{aug}}$\;

\textbf{return} $\mathcal{D}_{\mathrm{aug}},G_{\theta}$,$F_{\phi}$\;

\end{algorithm}

\subsection{Forward surrogate-assisted screening and objective-weighted inverse design}
\vspace{0.5\baselineskip}

The forward surrogate-assisted candidate screening and objective-weighted selection procedure are presented in Algorithm~\ref{alg:weighted_screening}. For each prescribed set of design objectives and loading conditions, the trained generative model produces multiple candidate designs from independently sampled Gaussian initial states. After geometric validity checks, the forward surrogate predicts the maximum von Mises stress and displacement of each valid candidate, while material volume is calculated analytically. The candidates are then ranked according to the weighted sum of absolute relative errors between their predicted responses and the prescribed objectives. By adjusting the objective weights, different designs can be selected from the same candidate pool to prioritize specific objectives. The selected designs are subsequently evaluated using independent high-fidelity finite element simulations to determine their actual performance. This procedure enables efficient exploration and selection of candidates while reserving computationally expensive numerical simulations for final validation.

\begin{algorithm}[htbp]
\caption{Forward surrogate-assisted screening and objective-weighted inverse design}
\label{alg:weighted_screening}

\KwIn{
Target objectives $\mathbf{y}^{\star}$;
loading conditions $\boldsymbol{\ell}$;
number of candidates $K$;
objective weight vectors $\mathcal{W}$;
trained inverses generative model $G_{\theta}$;
trained forward deterministic model $F_{\phi}$;
number of objectives $n_{o}$
}
\KwOut{
Selected designs $\mathbf{x}_{\mathbf{w}}^{\star}$
for all $\mathbf{w}\in\mathcal{W}$
}

$\mathbf{c}^{\star}\gets
(\mathbf{y}^{\star},\boldsymbol{\ell})$\;

$\mathcal{I}\gets\varnothing$\;

\For{$i=1,\ldots,K$}{

    Sample $\mathbf{z}_i\sim
    \mathcal{N}(\mathbf{0},\mathbf{I})$\;

    $\mathbf{x}_i\gets
    \operatorname{Decode}
    \big(G_{\theta}(\mathbf{z}_i;\mathbf{c}^{\star})\big)$\;

    \If{$\operatorname{IsGeometryValid}(\mathbf{x}_i)$}{

        $(\widehat{\sigma}_i,\widehat{u}_i)
        \gets F_{\phi}(\mathbf{x}_i,\boldsymbol{\ell})$\;

        $\widehat{\mathbf{y}}_i\gets
        \big(V(\mathbf{x}_i),
        \widehat{\sigma}_i,\widehat{u}_i\big)$\;

        $\mathcal{I}\gets
        \mathcal{I}\cup\{i\}$\;
    }
}

\If{$\mathcal{I}=\varnothing$}{
    \textbf{return} \textsc{Generation failure}\;
}

\For{$\mathbf{w}\in\mathcal{W}$}{

    \For{$i\in\mathcal{I}$}{

        $e_i(\mathbf{w})\gets
        \displaystyle\sum_{j=1}^{n_{o}}
        w_j
        \frac{
        \left|\widehat{y}_{ij}-y_j^{\star}\right|
        }{
        \left|y_j^{\star}\right|
        }$\;
    }

    $i_{\mathbf{w}}^{\star}\gets
    \displaystyle\arg\min_{i\in\mathcal{I}}
    e_i(\mathbf{w})$\;

    $\mathbf{x}_{\mathbf{w}}^{\star}\gets
    \mathbf{x}_{i_{\mathbf{w}}^{\star}}$\;

    Validate $\mathbf{x}_{\mathbf{w}}^{\star}$
    using high-fidelity finite element analysis\;
}

\textbf{return}
$\{\mathbf{x}_{\mathbf{w}}^{\star}:
\mathbf{w}\in\mathcal{W}\}$\;

\end{algorithm}

Here, the number of objectives is a predefined algorithm parameter. Although it is fixed at three in this study, the algorithm is generalizable to an arbitrary number of objectives.

\section{Implementation details}\label{sec:Implementation}

\subsection{Details of the two design cases}
\vspace{0.5\baselineskip}

\begin{figure}[htp]
    \centering
    \includegraphics[width=\linewidth]{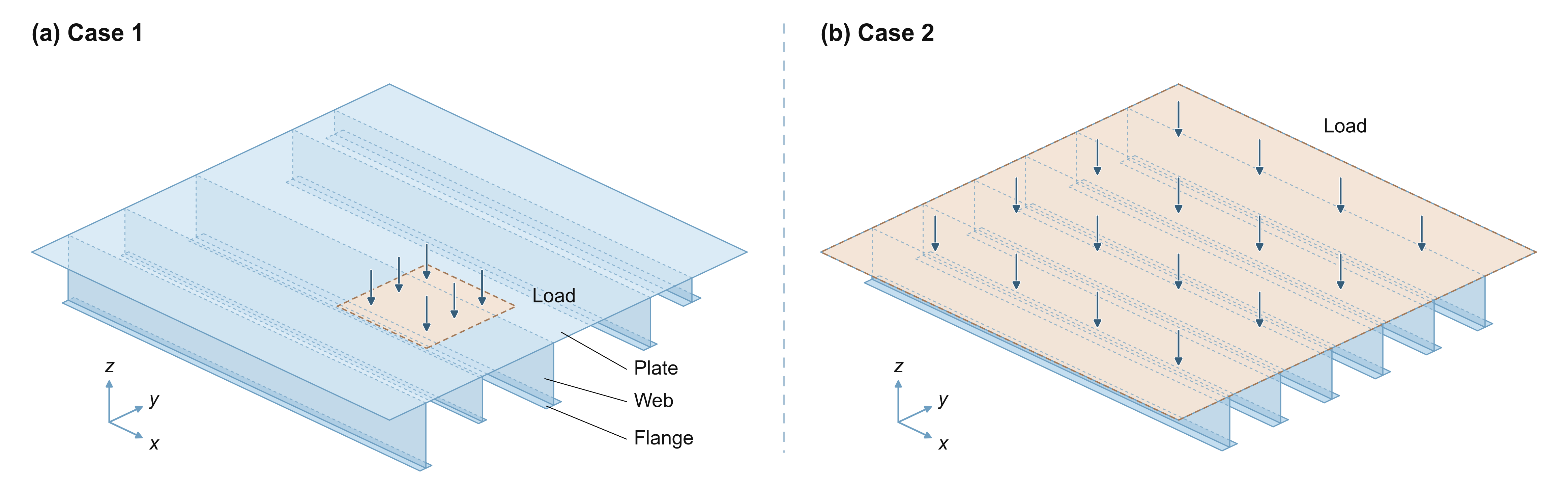}
    \caption{\textbf{Visualizations of the two design cases.} \textbf{a} Nonuniform stiffeners under randomized localized loading. \textbf{b} Uniform stiffeners under randomized uniform loading.}
    \label{fig:Case_Comparison}
\end{figure}

To provide a clearer and more intuitive understanding of the two design cases investigated in this work, we present additional visualizations in this section. As illustrated in Fig.~\ref{fig:Case_Comparison}, in Case 1, the stiffeners within each sample have independently varying design parameters and spatial positions, whereas in Case 2, all stiffeners within a given sample share identical design parameters and are uniformly spaced. Case 1 serves as the primary focus of this study, aiming to demonstrate the effectiveness of the proposed framework for more general and complex inverse design problems. In contrast, Case 2 represents a simplified design configuration commonly adopted in industrial practice to reduce design complexity and associated costs, thereby providing a practically relevant industrial reference case. Panel edges in both design cases are fixed (in both displacement and rotation). 

\subsection{Geometric representation and sampling ranges}
\vspace{0.5\baselineskip}

Given the challenges of representing thin-walled structures using octree- or voxel-based representations, this study adopts a more efficient parametric representation in which each structural component is characterized by its geometric parameters (i.e., thickness, width, or height) and spatial position (i.e., coordinates). The two design cases share the same overall plate dimensions and geometric parameter ranges for the plate and stiffener components, but differ in stiffener arrangement, loading conditions, and dataset size. In both cases, although panel dimensions can vary in real-life applications, they were fixed here to $2{,}000 \times 2{,}000$ mm to limit the computational cost of dataset generation, while the thickness, height, and width of individual structural components are sampled within prescribed ranges. Case 1 considers nonuniform stiffener arrangements with variable lateral positions, subject to a minimum center-to-center spacing constraint, and a localized pressure load applied at randomly sampled positions. In contrast, Case 2 employs uniformly spaced stiffeners and a spatially uniform pressure load with a randomly sampled magnitude. The number of stiffeners varies from two to six in both cases. The complete geometric parameter ranges, loading configurations, and numbers of generated samples are summarized in Table~\ref{tab:design_parameter_ranges}. These ranges are imposed only during dataset generation; during inference, the model can produce designs with geometric parameters that extend beyond them.

\begin{table}[htbp]
\centering
\small
\caption{Geometric design parameters, loading conditions, and dataset sizes for the two design cases.}
\label{tab:design_parameter_ranges}
\begin{tabular}{lll}
\toprule
\textbf{Parameter} &
\textbf{Case 1} &
\textbf{Case 2} \\
\midrule
Plate dimensions & $2{,}000 \times 2{,}000$ mm & $2{,}000 \times 2{,}000$ mm \\
Plate thickness & 10--20 mm & 10--20 mm \\
Web thickness & 10--20 mm & 10--20 mm \\
Web height & 100--300 mm & 100--300 mm \\
Flange thickness & 10--20 mm & 10--20 mm \\
Flange width & 40--100 mm & 40--100 mm \\
Number of stiffeners & 2--6 (integer) & 2--6 (integer) \\
Stiffener center position ($y$) &
\begin{tabular}[t]{@{}l@{}}
70--1,930 mm; \\
minimum spacing: 120 mm
\end{tabular} &
\begin{tabular}[t]{@{}l@{}}
Uniformly spaced; \\
determined by stiffener count
\end{tabular} \\
Loading area & $500 \times 500$ mm & Entire plate \\
Load center position ($x,y$) &
\begin{tabular}[t]{@{}l@{}}
$x,y \in [250,1750]$ mm; \\
independently sampled
\end{tabular} &
Not applicable \\
Pressure magnitude & 0.10 MPa & 0.05--0.10 MPa \\
\midrule
Number of original samples & 30,000 & 20,000 \\
\bottomrule
\end{tabular}
\end{table}

It is worth noting that, during the random generation of stiffeners in Case 1, the algorithm automatically checks for geometric overlap and verifies that the spacing between stiffeners exceeds a predefined minimum clearance. Samples that fail these geometric validity checks are discarded, and the sampling process continues until the required number of valid samples is obtained.

\subsection{Data generation}
\vspace{0.5\baselineskip}

The datasets used in this work were generated through high-fidelity finite element simulations. Python scripts executed in Abaqus/CAE automated batch preprocessing, including geometry construction, meshing, and the assignment of materials, boundary conditions, and loads. During meshing, the plate, webs, and flanges were represented by connected shell midsurfaces with shared junction nodes. AISI 304L stainless steel was modeled as isotropic and linearly elastic, with a Young's modulus of 193 GPa and a Poisson's ratio of 0.29. Structured meshes used S4R elements and five Simpson integration points through the thickness. A mesh convergence study was conducted to ensure the reliability of the numerical simulation results. The nominal element size was 10 mm, equivalent to 0.5\% of each side of the main plate, with local refinement to at least 15 elements over each stiffener web height and 12 across each full flange width.

Static analyses were performed in Abaqus/Standard with geometric nonlinearity disabled. The panel perimeter, including web and flange end edges, was fully clamped; thus, boundary conditions are not included as conditioning information in the models. Downward pressure was applied over a randomly positioned 500 × 500 mm patch at 0.1 MPa in Case 1, and uniformly over the plate at 0.05–0.1 MPa in Case 2. Maximum von Mises stress and displacement magnitude were extracted from high-fidelity finite element simulation results using stress values recorded at integration points and displacement values recorded at nodes, without contour averaging. Material volume was calculated analytically.

Cases 1 and 2 comprised 30,000 and 20,000 data points, respectively. An 80\% training, 10\% validation, and 10\% test split yielded 24,000 training, 3,000 validation, and 3,000 test samples for Case 1, and 16,000 training, 2,000 validation, and 2,000 test samples for Case 2. It should be noted that the test dataset is primarily used to evaluate the predictive performance of the forward surrogate models, as the diversity of designs generated by the inverse generative models necessitates high-fidelity numerical validation to assess their accuracy. For Case 1, symmetry augmentation reflected training geometries and load locations about the two main plate midlines, separately and jointly, while preserving the response labels. These three additional variants expanded the training set to 96,000 observations; validation and test sets remained unchanged. This symmetry-based augmentation reuses high-fidelity labels without additional simulations, whereas forward surrogate-assisted augmentation assigns predicted responses to newly sampled geometries.

\subsection{Numerical validation}
\vspace{0.5\baselineskip}

High-fidelity numerical validation is essential to this study and consists of three main stages: preprocessing, numerical solution, and postprocessing. First, the generated designs are decoded into physical geometric parameters that can be interpreted by the preprocessing scripts. These scripts then invoke Abaqus/CAE to construct the geometric models, generate finite element meshes, assign material properties, prescribe boundary conditions, and apply loading conditions, before exporting the models as input files. The generated input files are automatically submitted to the Abaqus solver for finite element analysis, producing the corresponding output database files. Subsequently, the postprocessing scripts read these files to extract and organize the required simulation results. The entire workflow is fully automated to improve computational efficiency and minimize manual intervention. Nevertheless, given the large number of experimental configurations investigated, high-fidelity numerical validation remains computationally expensive. Therefore, for each experimental configuration, we generate and validate designs under 200 conditioning inputs to keep the computational cost manageable. The finite element modeling and simulation settings are identical to those used for dataset generation, as described in the preceding subsection.

\subsection{Machine learning protocols and computational setup}
\vspace{0.5\baselineskip}

In this work, model architectures and training configurations were determined through systematic hyperparameter tuning, including network depth and width, embedding dimensions, learning rates, batch sizes, optimization schedules, and other relevant hyperparameters. For generative models, extensive hyperparameter tuning was first conducted based on velocity prediction errors for flow matching or noise prediction errors for diffusion models, followed by numerical validation of generated designs to verify the effectiveness of the selected configurations. For deterministic models, hyperparameter tuning can be performed directly based on their prediction errors. All models were trained to convergence, with separate training, validation, and test datasets to ensure unbiased performance evaluation. Consistent evaluation protocols were adopted across different models to ensure fair comparisons. Detailed model configurations, hyperparameter tuning procedures, and training settings are provided in \ref{app:Hyperparameter}.

The computational setup consisted of an Intel Core Ultra 7 265K CPU and an NVIDIA RTX 5080 GPU. Model training, inference, and numerical validation were all performed using this hardware. Detailed computational efficiency results and the corresponding experimental settings are provided in Section~\ref{subsec:Computational_efficiency}. For dataset generation, finite element simulations were executed in parallel on CPU resources provided by The University of British Columbia's Advanced Research Computing (ARC) Sockeye cluster.

\section{Results}\label{sec:Results}

\subsection{Overall performance of the proposed framework}\label{subsec:Overall_performance}
\vspace{0.5\baselineskip}

\subsubsection{Comparison of inverse modeling approaches}\label{subsubsec:Overall_comparison}
\vspace{0.5\baselineskip}

\begin{figure}[htp]
    \centering
    \includegraphics[width=\linewidth]{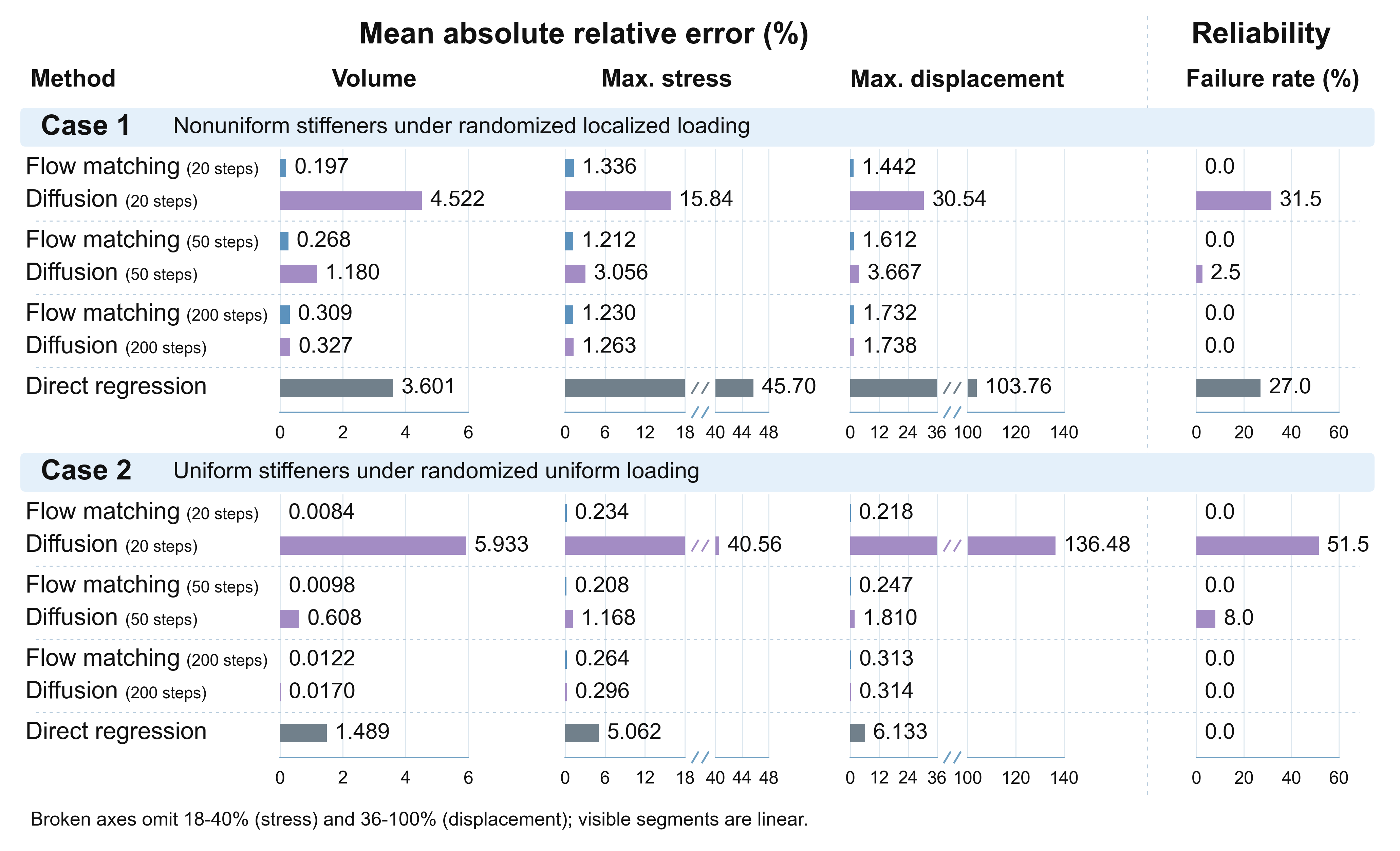}
    \caption{\textbf{Comparison between different modeling methods.} Generative model-based frameworks achieve design errors one to two orders of magnitude lower than deterministic regression, while flow matching maintains high accuracy with as few as 20 sampling steps, substantially outperforming diffusion models at 50 and 20 steps despite their comparable performance at 200 steps. Failed designs, defined as geometrically invalid configurations, are excluded from the error averaging.}
    \label{fig:Inverse_Design_Comparison}
\end{figure}

Figure~\ref{fig:Inverse_Design_Comparison} compares the performance of flow matching, diffusion models, and deterministic regression in the inverse design task considered in this study. To ensure a fair comparison, the flow matching and diffusion models employ identical backbone network architectures, training protocols, and model size. The deterministic regression baseline retains the same backbone blocks as the generative models, differing only in the removal of time embeddings and minor modifications to the input module, resulting in nearly identical model size. During generation, the initial noise samples are randomly drawn from a Gaussian distribution, and the identical samples are used for both flow matching and diffusion to eliminate variability arising from different noise realizations. Flow matching uses explicit Euler integration, whereas diffusion uses DDIM sampling. Both methods are evaluated using the same set of 200 distinct conditioning inputs unseen during training. The resulting designs are independently validated through high-fidelity finite element simulations, and the errors relative to the prescribed objectives are subsequently calculated and averaged across the 200 cases. Unless otherwise specified, all other experimental settings are kept consistent across the three approaches.

Two key observations emerge from these comparative experiments. First, generative models substantially outperform deterministic regression, achieving design errors one to two orders of magnitude lower than those of the deterministic baseline. Second, although the diffusion model approaches the performance of flow matching with 200 sampling steps, flow matching exhibits a substantial advantage when the number of steps is reduced to 50. Even at 20 steps, flow matching maintains its accuracy with no appreciable degradation, whereas diffusion models suffer a severe deterioration in performance. This finding demonstrates the superior sampling efficiency of flow matching for inverse design, achieving comparable or better accuracy than diffusion models with only one-tenth of the sampling steps. This advantage stems from flow matching's direct learning of a transport velocity field along a linear interpolation path, enabling accurate sampling with fewer integration steps than the iterative denoising process employed by the diffusion baseline \cite{JMLR:v26:23-1605}.

Two additional points are worth noting. First, flow matching maintains its accuracy with no appreciable degradation even when the number of sampling steps is reduced to 5, whereas the diffusion model effectively fails under this setting, rendering a meaningful comparison in Fig.~\ref{fig:Inverse_Design_Comparison} impractical. Therefore, additional results on the performance of flow matching with fewer sampling steps are provided in the next section. Second, the mean absolute relative error (MARE) is a stringent evaluation metric, as it is highly sensitive to samples with small ground-truth values. When evaluated using the range-normalized mean absolute error (MAE), defined as the MAE divided by the range of the corresponding objective, flow matching achieves errors of only 0.26\%, 0.21\%, and 0.063\% for volume, maximum von Mises stress, and maximum displacement, respectively, with 50 sampling steps in Case 1. It should also be noted that, unless explicitly stated otherwise, the results presented in this work were obtained using models trained without forward surrogate-assisted data augmentation.

\subsubsection{Performance of flow matching with few sampling steps}
\vspace{0.5\baselineskip}

\begin{figure}[htp]
    \centering
    \includegraphics[width=\linewidth]{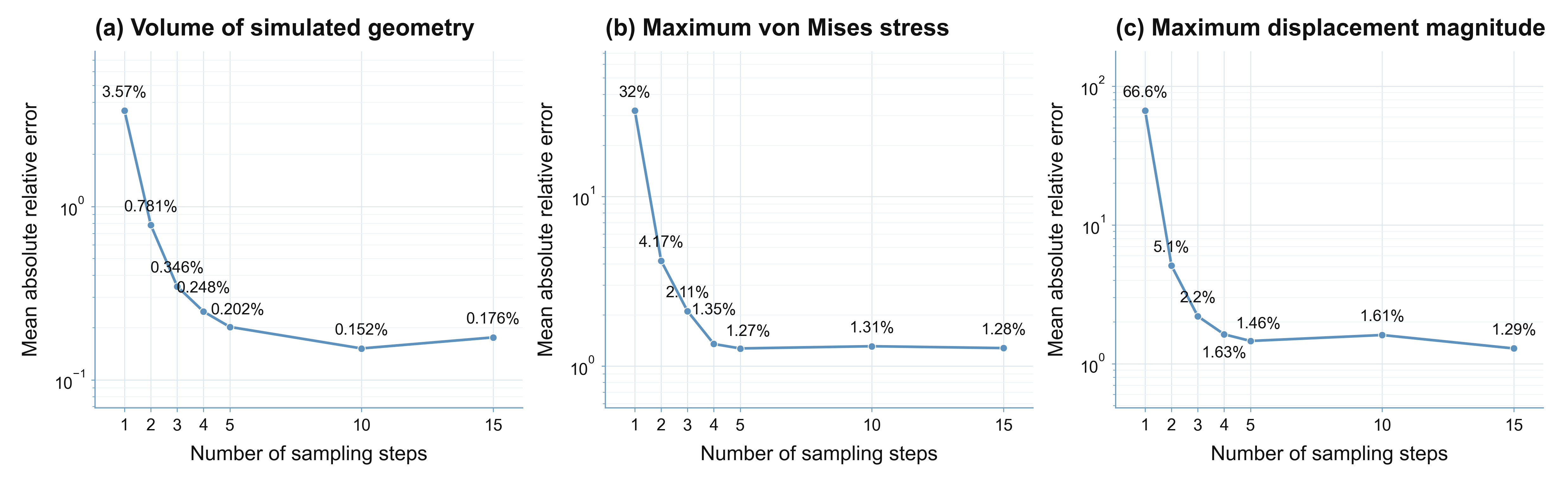}
    \caption{\textbf{Effect of sampling steps on flow matching inverse design accuracy.} Mean absolute relative errors in \textbf{a} volume, \textbf{b} maximum von Mises stress, and \textbf{c} maximum displacement are evaluated over the same 200 unseen conditions. The trained model and randomly sampled initial Gaussian noise realizations are kept fixed across all comparisons, and all generated designs are validated through high-fidelity numerical simulations.}
    \label{fig:Flow_Sampling_Steps}
\end{figure}

Earlier in this paper, we compared the design performance of flow matching with 200, 50, and 20 sampling steps against diffusion models and deterministic regression. Here, we provide additional results on the performance of flow matching with fewer sampling steps in Case 1, as presented in Fig.~\ref{fig:Flow_Sampling_Steps}. These experiments employ identical settings to those in Section~\ref{subsubsec:Overall_comparison}, including the same previously unseen conditioning inputs and randomly sampled initial Gaussian noise realizations. All reported errors are independently evaluated through high-fidelity numerical simulations.

The results demonstrate that flow matching maintains stable performance without substantial accuracy degradation even when the number of sampling steps is reduced to five. Further reducing the step count leads to a marked increase in design errors, although using only two or three sampling steps remains feasible for applications with less stringent accuracy requirements. Notably, flow matching can consistently generate geometrically valid designs across all experiments, achieving a failure rate of 0\% even with a single sampling step. In contrast, diffusion models become nearly ineffective as the sampling steps are further reduced, failing to generate valid designs for more than half of the conditioning inputs. Even among successfully generated designs, the errors remain substantial, rendering the reported average errors practically meaningless. These findings highlight the substantially greater sampling efficiency and reliability of flow matching for this class of inverse design problems. Specifically, flow matching can achieve comparable or superior accuracy to diffusion models using approximately 40–50 times fewer sampling steps, corresponding to a potential inference speedup of nearly two orders of magnitude when the computational cost per step is comparable.

\subsubsection{Examples of generated designs}
\vspace{0.5\baselineskip}

\begin{figure}[htp]
    \centering
    \includegraphics[width=\linewidth]{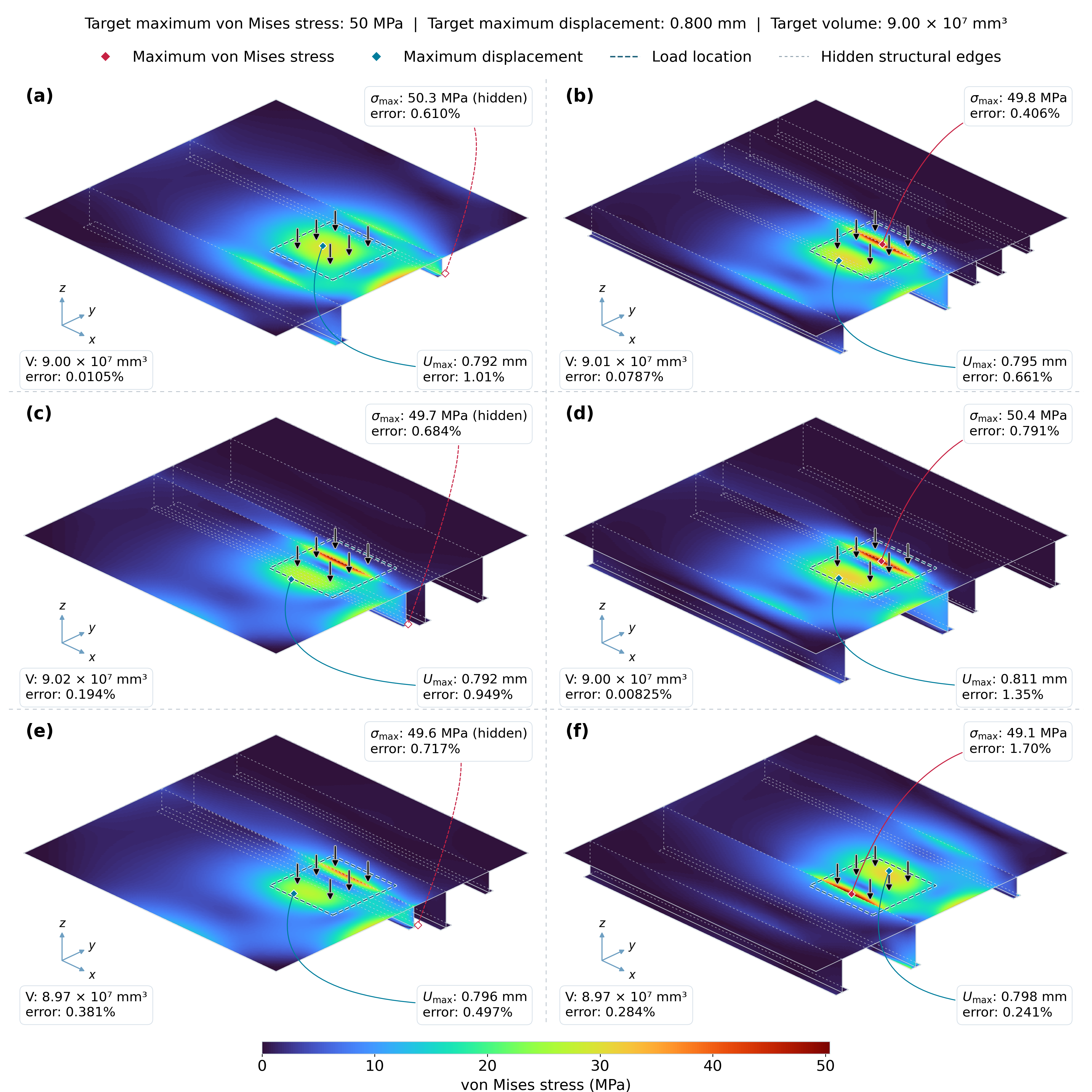}
    \caption{\textbf{Designs generated under identical unseen conditions.} \textbf{a}–\textbf{f}, Diverse designs generated by the flow matching model under identical design objectives and loading conditions. Despite substantial differences in their geometries, all generated designs exhibit nearly identical structural performance and closely match the prescribed targets. Although not readily visible in the figure, the thickness of each structural component also varies across the generated designs.}
    \label{fig:Samples_stress}
\end{figure}

Figure~\ref{fig:Samples_stress} presents structural designs generated by our flow matching-based framework, conditioned on identical design objectives and loading conditions that were not encountered during training, and initialized from different Gaussian noise samples. For each generated design, the ground-truth maximum stress, maximum displacement, and stress distribution are obtained through independent high-fidelity finite element simulations. Three key observations can be made. First, the actual structural responses of the generated designs closely match their prescribed targets, with only minor deviations across all objectives. Second, despite their nearly identical performance, the generated structures exhibit substantial geometric diversity, differing markedly in stiffener arrangements, individual stiffener geometries, and even the number of stiffeners. These results demonstrate that the proposed flow matching-based framework can simultaneously achieve accurate multi-objective matching and generate diverse structural configurations, rather than converging to a single deterministic solution. Third, the model demonstrates the ability to generate designs outside the training distribution. For example, the web thickness of the second stiffener in the design shown in Fig.~\hyperref[fig:Samples_stress]{\ref*{fig:Samples_stress}a} falls below the lower bound specified during dataset generation, highlighting the model's strong extrapolation capability.

The findings further provide evidence that the model successfully captures the inherently one-to-many nature of the inverse design mapping and generalizes to previously unseen conditioning inputs. Due to space limitations, only the top views of the von Mises stress contours are presented here. The corresponding underside views of the stress contours, along with the top and underside views of the displacement magnitude contours, and the visualizations of Case 2, are provided in \ref{app:Additional}.

\subsection{Performance comparison of architectures}
\vspace{0.5\baselineskip}

\subsubsection{Backbone of flow matching}
\vspace{0.5\baselineskip}

To evaluate the effectiveness of the proposed component-token transformer, we conduct comparative experiments using a residual multilayer perceptron (MLP) as the backbone of the flow matching model. The residual MLP is conditioned on the prescribed design objectives and loading information to predict the velocity of the current design state. A linear layer first projects the design vector into a hidden representation, which is subsequently processed by a stack of residual MLP blocks. The design conditions and continuous time are encoded separately, with Fourier features used for time encoding, and their embeddings are summed to form a shared conditioning vector. Within each block, this vector modulates the normalized features through adaptive layer normalization and gates the residual update. Finally, an activation function, layer normalization, and a linear projection map the hidden representation to a velocity vector in the standardized design space.

The hyperparameters of the residual MLP are tuned independently, following a procedure similar to that described in \ref{app:Hyperparameter}. To further assess whether increasing model capacity could improve its performance, we additionally train two variants of the selected residual MLP configuration, doubling either the hidden width or the number of residual blocks. The generated designs are subsequently evaluated through high-fidelity numerical simulations to confirm that further increasing model capacity no longer yields substantial improvements in design accuracy.

The experimental results demonstrate that the flow matching model with a component-token transformer backbone consistently outperforms its residual MLP counterpart across all three design objectives (Table~\ref{tab:transformer_mlp_comparison}). Both models are evaluated using the same 200 held-out conditioning inputs under identical sampling protocols. The transformer achieves substantial reductions in mean absolute relative error, with the largest improvement observed for maximum von Mises stress.

\begin{table}[htbp]
\centering
\small
\caption{Comparison of design errors between the component-token transformer and residual MLP backbones. Errors are reported as mean absolute relative errors.}
\label{tab:transformer_mlp_comparison}
\begin{tabular}{lccc}
\toprule
\textbf{Design objective} &
\textbf{Residual MLP} &
\textbf{Transformer} &
\textbf{Error reduction} \\
\midrule
Volume & 0.421\% & 0.268\% & 36.5\% \\
Maximum von Mises stress & 2.358\% & 1.212\% & 48.6\% \\
Maximum displacement & 2.479\% & 1.612\% & 35.0\% \\
\bottomrule
\end{tabular}
\end{table}

\subsubsection{Forward surrogate}
\vspace{0.5\baselineskip}

In this experiment, both component-token transformer-based and residual MLP-based forward surrogate models were trained to convergence using the same dataset. Since forward modeling is a deterministic regression task, their predictive performance can be directly evaluated against the ground-truth responses in a held-out test set, without requiring additional numerical simulations. For Case 1, the test set comprises 3,000 samples. As summarized in Table~\ref{tab:forward_surrogate_comparison}, the component-token transformer substantially outperforms the residual MLP in predicting both maximum von Mises stress and maximum displacement magnitude, reducing their mean absolute relative errors by 79.81\% and 86.56\%, respectively. It is worth noting that material volume can be calculated directly and efficiently from the known geometric parameters. Therefore, the forward surrogate does not predict volume, and this objective is consequently omitted from Table~\ref{tab:forward_surrogate_comparison}.

\begin{table}[htbp]
\centering
\small
\caption{Comparison of the predictive accuracy of the component-token transformer and residual MLP forward surrogate models on the Case 1 test set. Errors are reported as mean absolute relative errors.}
\label{tab:forward_surrogate_comparison}
\begin{tabular}{lccc}
\toprule
\textbf{Design objective} &
\textbf{Residual MLP} &
\textbf{Transformer} &
\textbf{Error reduction} \\
\midrule
Maximum von Mises stress & 3.658\% & 0.739\% & 79.81\% \\
Maximum displacement & 7.074\% & 0.951\% & 86.56\% \\
\bottomrule
\end{tabular}
\end{table}

Although the component-token transformer reduces the mean absolute relative errors of the forward surrogate to below 1\%, its predictions remain subject to inaccuracies. This underscores the importance of relying on high-fidelity numerical simulations for final design validation. Nevertheless, the surrogate achieves sufficient predictive accuracy to support data augmentation and candidate screening, thereby substantially improving the performance of the proposed framework.

\subsection{Performance of forward surrogate-assisted data augmentation}
\vspace{0.5\baselineskip}

\begin{figure}[htp]
    \centering
    \includegraphics[width=\linewidth]{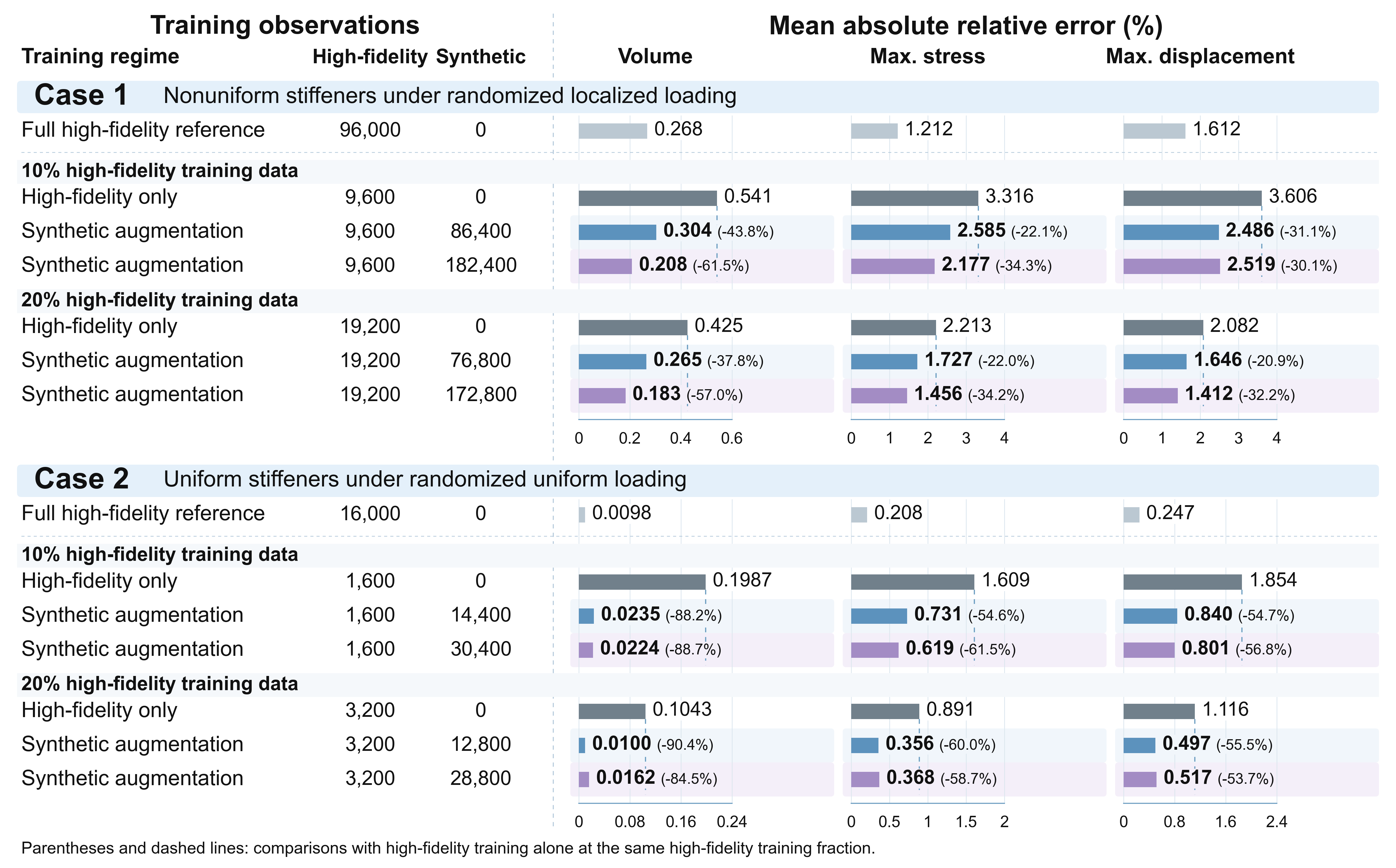}
    \caption{\textbf{Performance of forward surrogate-assisted data augmentation.} This approach substantially reduces design errors under data-scarce conditions, achieving accuracy comparable to training on the full high-fidelity dataset using only 20\% of the original high-fidelity data supplemented with synthetic data. In these experiments, the number of flow matching sampling steps is set to 50.}
    \label{fig:Synthetic_Augmentation_Comparison}
\end{figure}

In industrial applications, high-fidelity training data are often scarce and expensive to generate. To address this challenge, we develop a data augmentation strategy that leverages a forward surrogate model to assist generative models. Specifically, a forward surrogate is first trained on the available high-fidelity dataset. Additional valid geometries and loading conditions are then sampled, with stress and displacement predicted by the surrogate and volume calculated analytically. The resulting synthetic samples are combined with the original high-fidelity data to train the generative inverse model, expanding the training set without additional finite element simulations. The effectiveness of this strategy is demonstrated in Fig.~\ref{fig:Synthetic_Augmentation_Comparison}, where only 10\% or 20\% of the original high-fidelity training dataset is made available to the framework. 

The results show that the proposed augmentation approach substantially reduces the errors of the generative model under data-scarce conditions. Notably, using only 20\% of high-fidelity data supplemented with synthetic data equivalent to 180\% of the original dataset size, the model achieves accuracy comparable to that obtained using the full high-fidelity dataset. This corresponds to an 80\% reduction in high-fidelity data requirements, and surrogate-based data generation incurs negligible computational cost compared with high-fidelity numerical simulations. All experiments described above employ identical model and inference settings, along with the same 200 previously unseen conditioning inputs and randomly sampled initial noise realizations. All generated designs are evaluated through high-fidelity numerical simulations.

\subsection{Performance of forward surrogate-assisted screening}\label{subsec:screening}
\vspace{0.5\baselineskip}

As demonstrated in Fig.~\ref{fig:Samples_stress}, our flow matching framework can generate diverse structural designs that closely match the prescribed objectives. Owing to the stochastic nature of the initial noise, the quality of individual candidates may vary. To further improve framework performance with negligible additional computational overhead, we introduce a screening strategy where the structural responses are predicted with a surrogate. Specifically, a predefined number of candidate designs are generated for each prescribed condition using different Gaussian noise samples. After geometric validity checks, the forward surrogate predicts the maximum stress and displacement, while volume is calculated analytically. Among the generated candidates, the design with the lowest sum of weighted absolute relative errors across the three objectives is selected. It is worth noting that finite element simulation is impractical for repeated design evaluation due to its substantial computational cost and the need for additional interfaces and numerical software. Our experiments show that, on identical hardware, finite element simulation is approximately $10^{5}$ times more computationally expensive than our surrogate model, even when only simulation runtime is considered, excluding preprocessing and other overhead.

Furthermore, the relative importance of individual design objectives may vary across engineering applications, motivating a flexible screening mechanism that prioritizes one or multiple objectives while accounting for the others. Accordingly, objective-specific weights are assigned to the absolute relative errors used for candidate ranking. Increasing the weight of a particular objective favors candidates with smaller errors in that objective, enabling preference-dependent selection from the generated candidate pool without retraining the generative model.

\begin{figure}[htp]
    \centering
    \includegraphics[width=\linewidth]{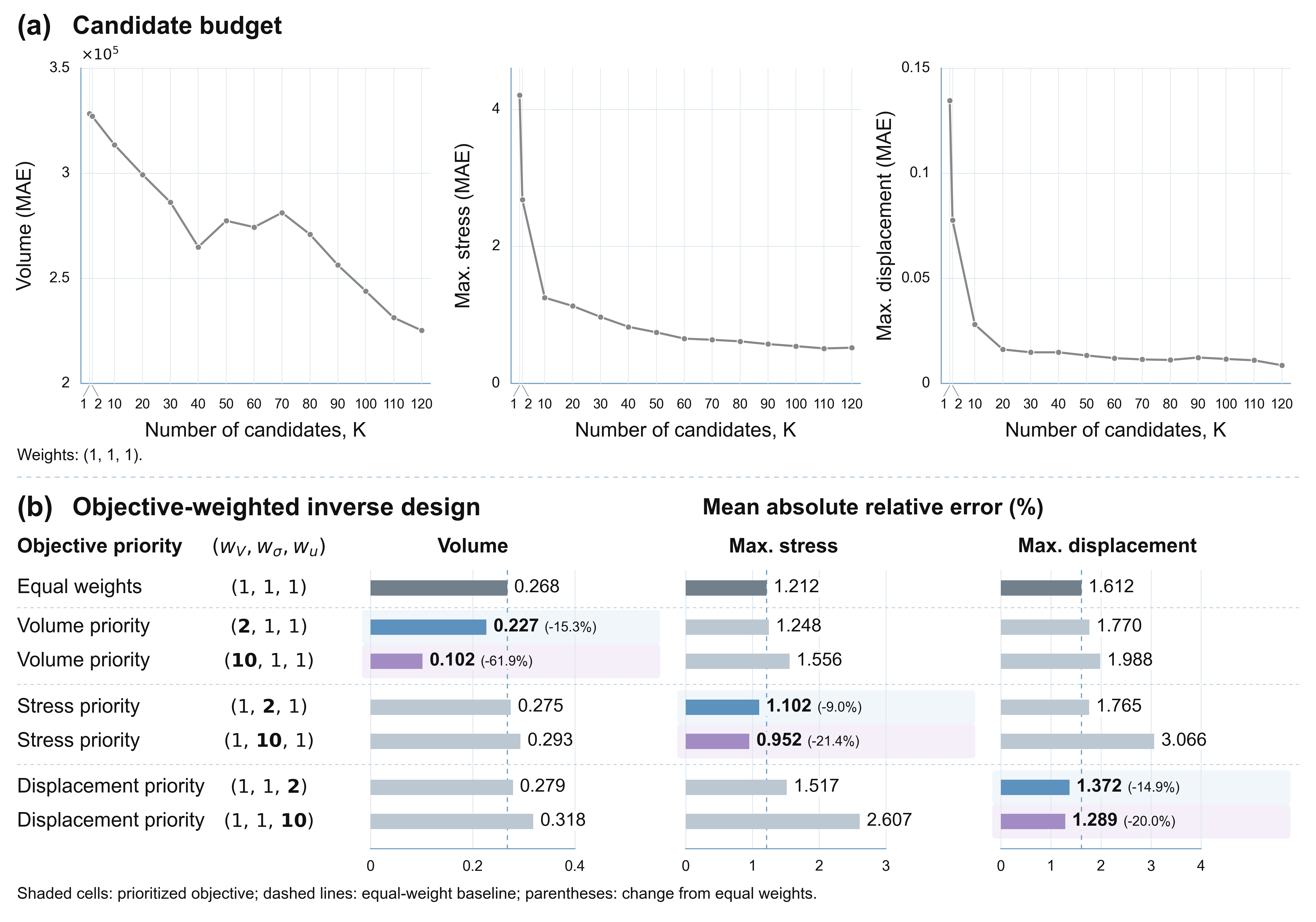}
    \caption{\textbf{Performance of forward surrogate-assisted candidate screening.} \textbf{a.} Effect of the number of candidates on the final design error. This parameter specifies how many candidate designs are generated for each conditioning input using independently sampled Gaussian initial noise. The volume error decreases more slowly because its relative error is substantially smaller than the errors for the other two objectives, leading the equally weighted selection criterion to prioritize reducing those larger errors. \textbf{b.} Increasing the weight assigned to a prioritized objective progressively improves its matching accuracy.}
    \label{fig:Screening_Strategy_Analysis}
\end{figure}

Figure~\ref{fig:Screening_Strategy_Analysis} illustrates the effects of the number of candidates and objective-specific error weights on the design accuracy of the proposed framework. All reported results are independently validated through high-fidelity finite element analysis. Figure~\hyperref[fig:Screening_Strategy_Analysis]{\ref*{fig:Screening_Strategy_Analysis}a} demonstrates that forward surrogate-assisted candidate screening substantially improves design accuracy, with significant error reductions achieved using only 10 to 20 candidates. Further increasing the candidate pool size continues to reduce errors, although with diminishing improvements. Figure~\hyperref[fig:Screening_Strategy_Analysis]{\ref*{fig:Screening_Strategy_Analysis}b} shows that increasing the weight assigned to a particular objective improves its matching accuracy while having only a limited impact on the remaining objectives. Moreover, the proposed screening procedure is highly efficient, requiring only milliseconds of computation. Additional analyses of computational efficiency are provided in Section~\ref{subsec:Computational_efficiency}.

\subsection{Computational efficiency}\label{subsec:Computational_efficiency}
\vspace{0.5\baselineskip}

We evaluate the computational efficiency of the proposed framework using Case 1. All timing experiments are repeated 30 times, and the average wall-clock times are reported. The hardware consists of an NVIDIA RTX 5080 GPU and an Intel Core Ultra 7 265K CPU, with all CPU computations restricted to a single logical core. For the generative framework, we employ the component-token transformer backbone with 50 flow matching sampling steps, generating 100 candidates per conditioning input, followed by geometric validity checks and forward surrogate-assisted candidate screening to select the final design. This represents a conservative configuration, as our preceding experiments demonstrate that substantially fewer sampling steps and candidates can already achieve high design accuracy. The inference times are summarized in Table~\ref{tab:inference_efficiency}. The total computational cost of conventional simulation-driven iterative design is difficult to estimate, as it strongly depends on the number of design iterations and the associated numerical simulations. Therefore, we report the computational time of a single forward finite element simulation only as a reference, rather than as a directly comparable measure of design efficiency. These timings are obtained using Abaqus on the same CPU, including preprocessing, numerical solution, and postprocessing, as summarized in Table~\ref{tab:fem_efficiency}. Conventional forward design workflows often require hundreds or even thousands of numerical simulations, suggesting that the proposed framework can offer substantially greater computational efficiency than traditional simulation-driven iterative design approaches.

\begin{table}[htbp]
\centering
\small
\caption{Average inference time per conditioning input for the proposed framework using 50 flow matching steps and 100 candidates.}
\label{tab:inference_efficiency}
\begin{tabular}{lcc}
\toprule
\textbf{Computational stage} &
\textbf{GPU (s)} &
\textbf{CPU (s)} \\
\midrule
Candidate generation & 0.16972 & 1.11147 \\
Decoding and geometric validity checks & 0.00492 & 0.00489 \\
Forward surrogate-assisted screening & 0.00506 & 0.02343 \\
\midrule
\textbf{Total (one selected design)} &
\textbf{0.17970} & \textbf{1.13979} \\
\bottomrule
\end{tabular}
\end{table}

\begin{table}[htbp]
\centering
\small
\caption{Average computational time for a single forward finite element simulation using CPU.}
\label{tab:fem_efficiency}
\begin{tabular}{lc}
\toprule
\textbf{Computational stage} &
\textbf{CPU (s)} \\
\midrule
CAE modeling, meshing, and input file generation & 1.340 \\
Abaqus solution, including input processing and output writing & 18.544 \\
Extraction of maximum stress and displacement from the result file & 0.046 \\
\midrule
\textbf{Total} & \textbf{19.930} \\
\bottomrule
\end{tabular}
\end{table}

GPU-based finite element timings are not reported because GPU acceleration is not always effective for numerical simulations, particularly for problems where computational parallelism is insufficient to offset GPU-related overhead, as confirmed by our preliminary tests. Moreover, the reported inference configuration is deliberately conservative. Our experiments demonstrate that flow matching maintains high accuracy with only five sampling steps, suggesting that candidate generation could be accelerated by approximately another factor of ten. Forward surrogate-assisted screening itself accounts for only 2.8\% and 2.1\% of the total inference time on the GPU and CPU, respectively, making its computational overhead nearly negligible. Furthermore, the experiments in Section~\ref{subsec:screening} show that screening only 10--20 candidates already provides substantial accuracy improvements, indicating considerable potential for further efficiency gains. These results demonstrate that the proposed generation-and-screening framework enables highly efficient inverse design while substantially reducing dependence on computationally expensive numerical simulations.

The forward surrogate model incurs negligible computational overhead, requiring approximately \(2 \times 10^{-4}\) seconds per prediction even when executed on a single CPU core, corresponding to a speedup of approximately \(10^5\) over numerical simulations. With GPU acceleration, the amortized inference time per prediction can be further reduced by one to two orders of magnitude, reaching the microsecond scale and substantially outperforming conventional numerical simulations in computational efficiency. Given the extremely short execution times and the associated challenges in obtaining precise timing measurements, we restrict this comparison to orders of magnitude rather than reporting exact speedup factors.

\section{Conclusion}\label{sec:Conclusion}

The generation-and-screening framework proposed in this work enables multi-objective inverse design of thin-walled structures, achieving high design accuracy and strong generalization capabilities, as independently validated through high-fidelity finite element simulations. Through careful comparative experiments, we demonstrate that generative models are better suited to such inverse design tasks than deterministic regression, while flow matching achieves comparable or superior design accuracy to diffusion models with substantially fewer sampling steps. The proposed component-token transformer backbone effectively captures the influence of spatial arrangements of nonuniform structural components on mechanical performance, substantially outperforming the residual MLP baseline. Furthermore, our forward surrogate-assisted data augmentation strategy enables the generative model to achieve accuracy comparable to that obtained with the full training dataset using only 20\% of the original high-fidelity data. Finally, millisecond-scale surrogate-assisted candidate screening further improves the accuracy of the designs while enabling flexible, objective-weighted design screening.

The advantage of the proposed flow matching-based framework lies in its ability to directly model the inverse design process, offering the potential for several orders of magnitude of acceleration over conventional iterative, simulation-driven design workflows. Moreover, the generative model can produce geometrically diverse designs with nearly identical structural performance, providing opportunities for integration with optimization frameworks.

Building on these capabilities, the framework offers several promising directions for extension, including applications to more complex mechanical problems involving path-dependent material behavior and large deformations, as well as multidisciplinary inverse design incorporating objectives from other physical domains, such as acoustics. From an architectural perspective, the component-token transformer also holds promise for extension into a multiscale design framework, enabling the simultaneous optimization of structural configurations and their constituent heterogeneous materials. Together, these directions highlight the potential of the proposed approach to evolve into a general-purpose framework for inverse structural design. Finally, the generation-and-screening inverse design framework, together with the forward surrogate-assisted data augmentation and candidate screening strategies, offers broadly applicable ideas that can be adapted to inverse design problems across disciplines beyond engineering.


\section*{CRediT authorship contribution statement}

\textbf{Yijing Zhou:} Conceptualization, Methodology, Software, Validation,
Formal analysis, Investigation, Writing~-- original draft, Writing~-- review \& editing.
\textbf{Jasmin Jelovica:} Conceptualization, Supervision,
Writing~-- review \& editing, Funding acquisition.

\section*{Authors' note on AI Tools}

During the preparation of this work, the authors used ChatGPT in order to enhance the readability. After using this tool/service, the authors reviewed and edited the content as needed and take full responsibility for the content of the publication.

\section*{Declaration of competing interest}

The authors declare that they have no known competing financial interests or personal relationships that could have appeared to influence the work reported in this paper.

\section*{Code availability}

Upon acceptance of the manuscript, the code associated with this research will be made publicly available on GitHub.

\section*{Acknowledgements}

This research was financially supported by the Natural Sciences and Engineering Research Council of Canada (NSERC) through Discovery Grant RGPIN-2025-04421 and Alliance Advantage Grant ALLRP 607677-25. Additional financial support was provided by Seaspan Shipyards and through the Four Year Doctoral Fellowship (4YF) from The University of British Columbia. Computational support was provided by Advanced Research Computing at The University of British Columbia and the Digital Research Alliance of Canada through access to research computing resources and services.

\appendix

\setcounter{figure}{0}
\setcounter{table}{0}
\section{Hyperparameter tuning}\label{app:Hyperparameter}

\begin{figure}[htp]
    \centering
    \includegraphics[width=\linewidth]{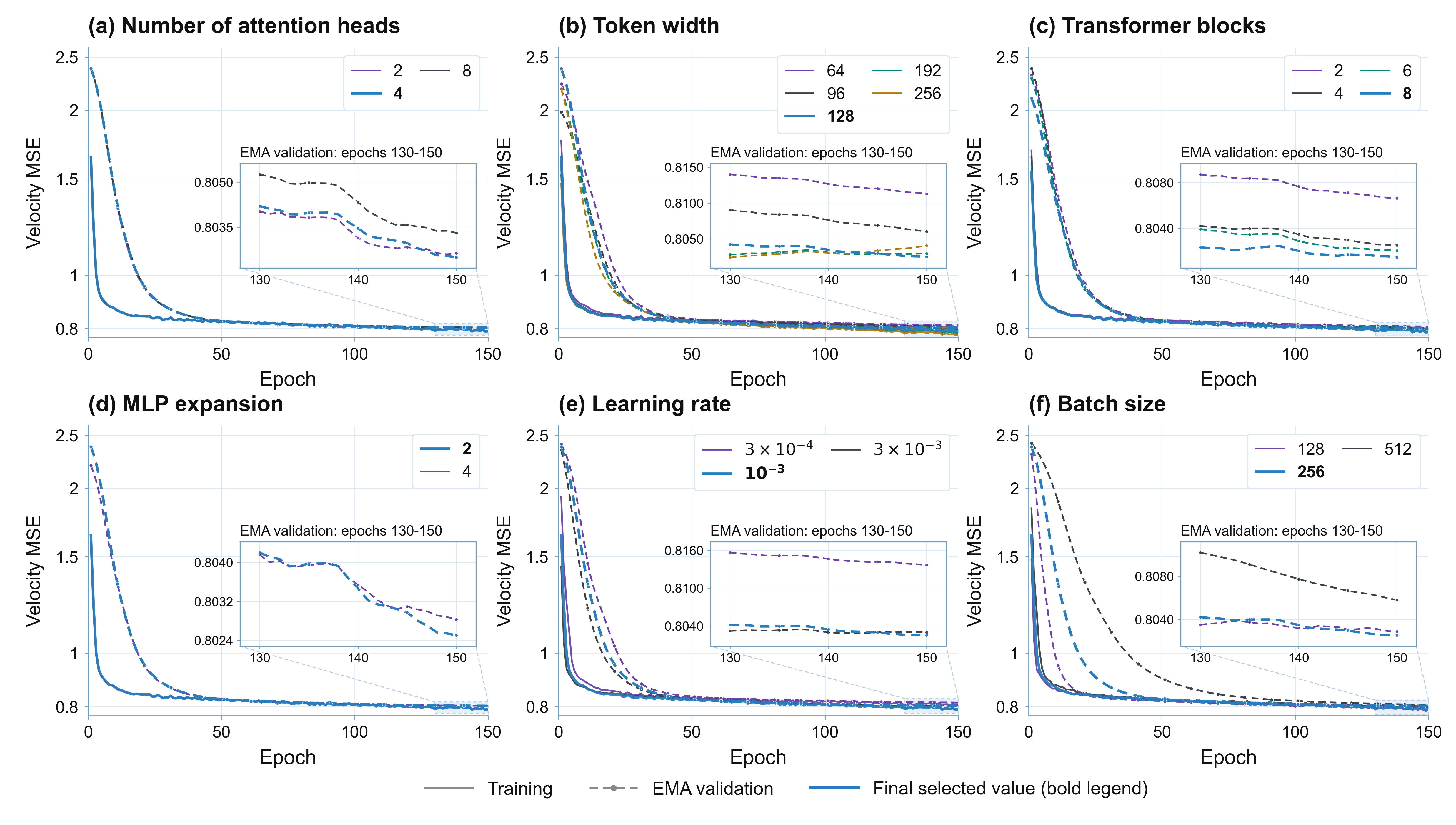}
    \caption{\textbf{Effect of hyperparameters on component-token transformer performance.} Panels compare \textbf{a} attention head count, \textbf{b} token width, \textbf{c} transformer block count, \textbf{d} MLP expansion ratio, \textbf{e} learning rate, and \textbf{f} batch size. Solid and dashed curves show training and EMA validation velocity MSE, respectively, over 150 epochs. Colors denote parameter values. Bold legend entries mark values selected through the complete staged tuning procedure; comparisons retain the common reference configuration described in the text. Insets enlarge EMA validation over epochs 130–150 using linear y-axes; main y-axes are logarithmic.}
    \label{fig:Transformer_Tuning}
\end{figure}

The architecture of the component-token transformer employed as the backbone of the generative model is illustrated in Figure~\ref{fig:Flow_Transformer}. Its hyperparameters were tuned in three stages using the flow matching objective, followed by a final round of numerical validation to assess the effectiveness of the selected configuration. We first screened predefined configurations, retrained the four best-performing configurations with a longer training budget, and assessed the two finalists over three independent runs each. The final configuration was selected by averaging validation performance across those runs. In addition, we used an exponential moving average (EMA) of the model weights to smooth fluctuations from individual training updates and improve prediction stability. We trained the models using AdamW, a variant of Adam that decouples weight decay from the gradient update. Conditions and design variables were standardized using training-set statistics. Fig.~\ref{fig:Transformer_Tuning} shows the 150-epoch training and EMA validation curves for selected hyperparameter comparisons. The inset in each panel magnifies the closely spaced EMA validation curves near the lower-right corner so that their differences are easier to distinguish. The hyperparameters selected through the aforementioned tuning process are summarized in Table~\ref{tab:transformer_hyperparameters}. Under this configuration, the model contains approximately 1.9 million trainable parameters.

\begin{table}[htbp]
\centering
\small
\caption{Architecture and training hyperparameters of the component-token transformer backbone.}
\label{tab:transformer_hyperparameters}
\begin{tabular}{llll}
\toprule
\multicolumn{2}{c}{\textbf{Model architecture}} &
\multicolumn{2}{c}{\textbf{Training configuration}} \\
\cmidrule(lr){1-2} \cmidrule(lr){3-4}
\textbf{Hyperparameter} & \textbf{Value} &
\textbf{Hyperparameter} & \textbf{Value} \\
\midrule
Number of Transformer blocks & 8 &
Batch size & 256 \\
Token width & 128 &
Peak learning rate & $1 \times 10^{-3}$ \\
Number of attention heads & 4 &
Learning rate warmup & 5 epochs \\
MLP expansion ratio & 2 &
Learning rate schedule & Cosine decay \\
Fourier time features & 32 &
Minimum learning rate & 5\% of peak rate \\
Activation function & SiLU &
EMA decay & 0.999 \\
\bottomrule
\end{tabular}
\end{table}

It is important to emphasize that the preceding hyperparameter tuning was based on the mean squared error (MSE) of the predicted velocity field rather than the accuracy of the generated designs. This choice was motivated by the substantial computational cost of high-fidelity numerical validation, which makes its extensive use in large-scale hyperparameter optimization impractical. However, velocity prediction error does not necessarily exhibit a strictly monotonic relationship with the final design accuracy, as generation quality also depends on how prediction errors propagate along the sampling trajectories and accumulate during numerical integration.

To further assess the selected transformer configuration at the design level, we trained two additional flow matching variants on the same dataset, doubling either the token width from 128 to 256 or the number of transformer blocks from 8 to 16. The designs were evaluated using the same 200 held-out conditioning inputs, with maximum von Mises stress and maximum displacement obtained through high-fidelity finite element simulations and volume calculated analytically. The relative changes in mean absolute relative error compared with the reference configuration are summarized in Table~\ref{tab:transformer_capacity_comparison}.

\begin{table}[htbp]
\centering
\small
\caption{Relative changes in mean absolute relative error compared with the selected backbone configuration. Positive values indicate increased errors, whereas negative values indicate improvements.}
\label{tab:transformer_capacity_comparison}
\begin{tabular}{lccc}
\toprule
\textbf{Configuration} &
\textbf{Volume} &
\textbf{Max. stress} &
\textbf{Max. displacement} \\
\midrule
Double width (256) & +37.71\% & +33.60\% & -4.62\% \\
Double blocks (16) & +2.39\% & +6.23\% & -10.16\% \\
\bottomrule
\end{tabular}
\end{table}

Both larger variants exhibited increased volume and stress errors, despite achieving reduced displacement errors. Despite these relative changes, the absolute reduction in mean absolute relative error remained within 0.164 percentage points of the reference configuration across displacements. Overall, neither larger variant yielded a meaningful improvement in accuracy, and both exhibited degraded performance for certain objectives, indicating that increasing model capacity did not consistently improve design accuracy. It is also worth noting that all generative models in this study were independently tuned following the procedure described above, and the optimized architecture hyperparameters were identical for flow matching and diffusion. A similar tuning procedure was adopted for the deterministic forward surrogate models, their performance could be evaluated against the ground-truth test data without requiring additional high-fidelity numerical validation.

\setcounter{figure}{0}
\setcounter{table}{0}
\section{Additional results}\label{app:Additional}

\subsection{Additional results of Case 1}
\vspace{0.5\baselineskip}

\begin{figure}[htp]
    \centering
    \includegraphics[width=\linewidth]{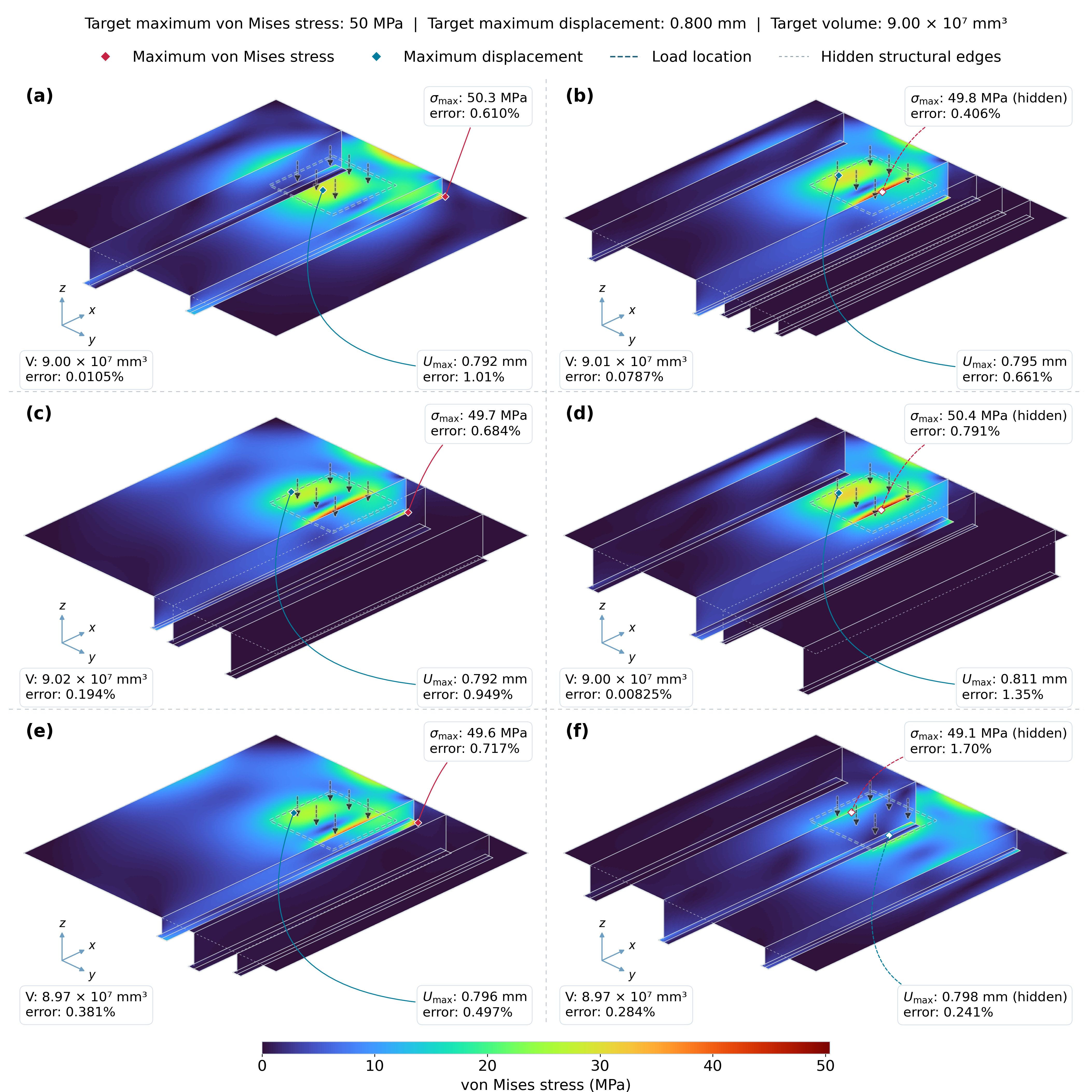}
    \caption{\textbf{von Mises stress viewed from below (Case 1).} Numerically evaluated von Mises stress contours for the same six designs in Figure~\ref{fig:Samples_stress} of the main text, shown from below to reveal the stress distribution along the stiffener webs and flanges. Open diamonds identify points hidden from this viewpoint, and fine dashed lines trace hidden structural edges. The dashed patch outline and arrows indicate the location and direction of the applied pressure.}
    \label{fig:Samples_stress_underside}
\end{figure}

\begin{figure}[htp]
    \centering
    \includegraphics[width=\linewidth]{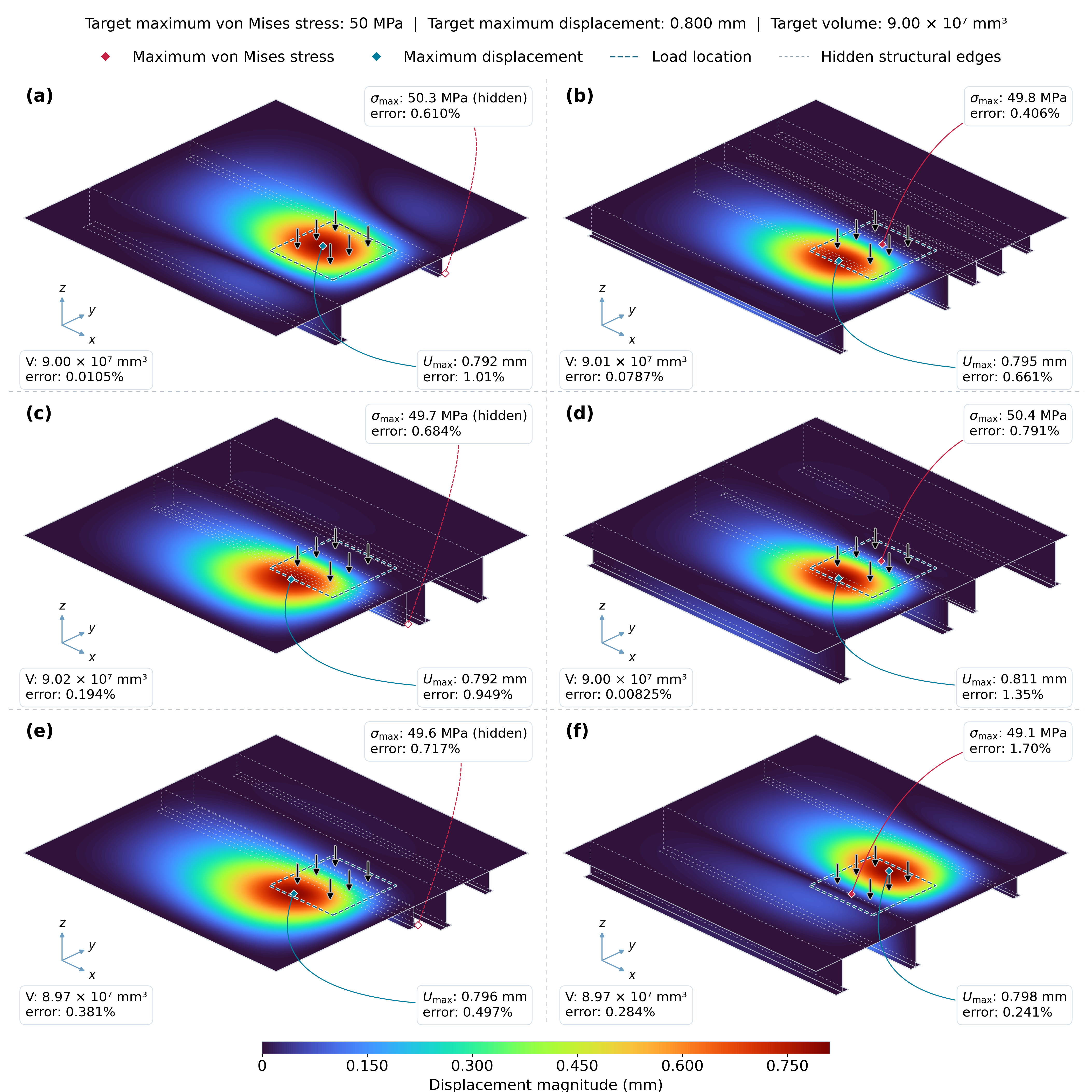}
    \caption{\textbf{Displacement magnitude viewed from above (Case 1).} Numerically evaluated displacement magnitude contours for the six flow matching designs shown in Figure~\ref{fig:Samples_stress} of the main text, plotted on their undeformed geometries. The shared color scale gives displacement magnitude in millimetres.}
    \label{fig:Samples_displacement}
\end{figure}

\begin{figure}[htp]
    \centering
    \includegraphics[width=\linewidth]{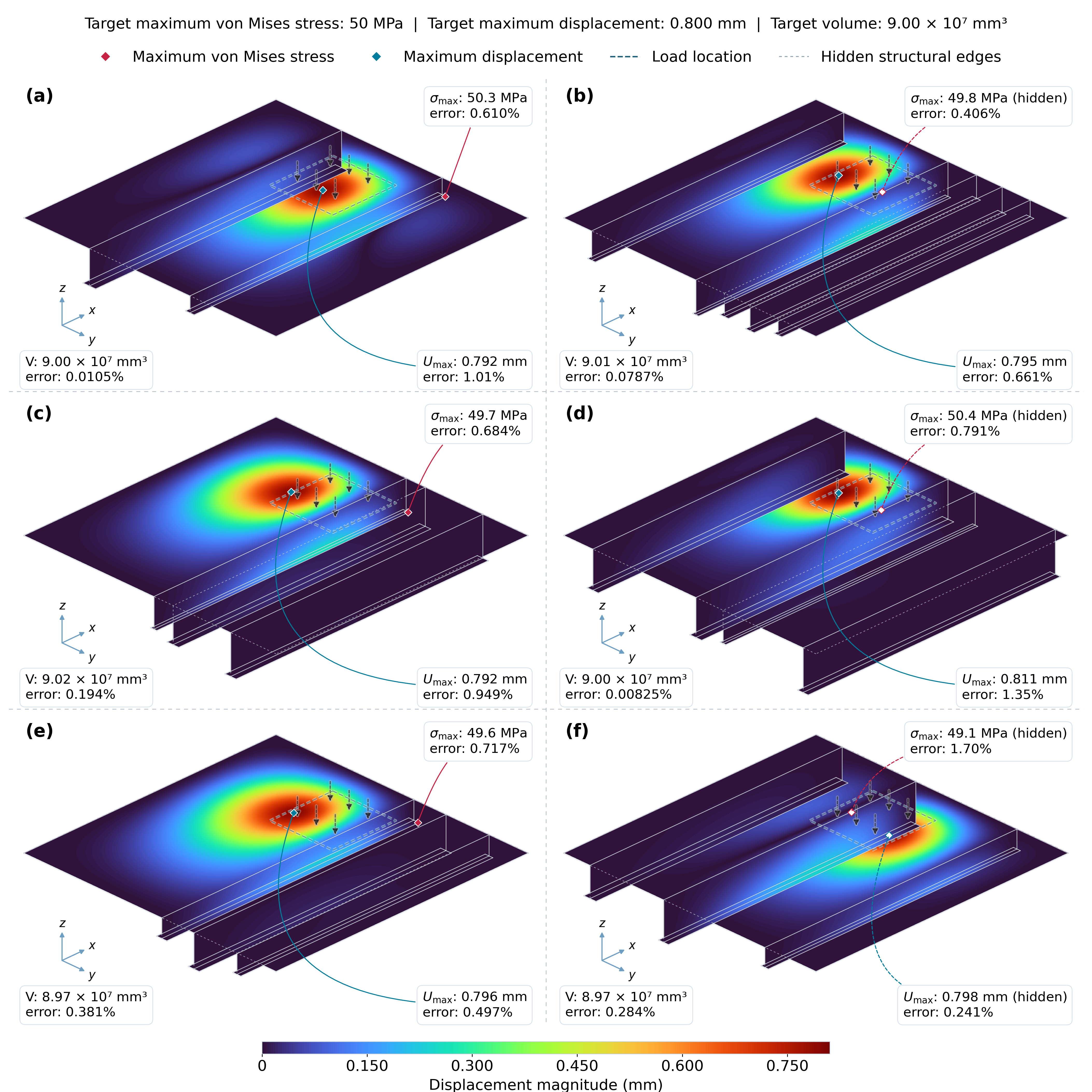}
    \caption{\textbf{Displacement magnitude viewed from below (Case 1).} Numerically evaluated displacement magnitude contours for the same six designs (Figure~\ref{fig:Samples_stress} of the main text), shown from below to expose the stiffeners and the adjacent regions.}
    \label{fig:Samples_displacement_underside}
\end{figure}

In the main text, Figure~\ref{fig:Samples_stress} demonstrates that the proposed framework can generate geometrically diverse designs that closely match the prescribed objectives under identical conditioning inputs. However, due to space limitations, only the von Mises stress contour plots viewed from above are presented. To provide a more comprehensive visualization of the regions obscured in the top views, as well as the displacement fields, we present the corresponding underside views of the von Mises stress contours and the top and underside views of the displacement magnitude contours for the same designs in Figs.~\ref{fig:Samples_stress_underside}, \ref{fig:Samples_displacement}, and \ref{fig:Samples_displacement_underside}, respectively. Table~\ref{tab:case1_design_vectors} presents the denormalized geometric design vectors corresponding to the six designs shown in Figs.~\hyperref[fig:Samples_stress_underside]{\ref*{fig:Samples_stress_underside}a}--\hyperref[fig:Samples_stress_underside]{\ref*{fig:Samples_stress_underside}f}. For this conditioning input, taking the leftmost corner of the plate in the top view as the origin, the load is centered at $(x,y,z)=(1500,950,0)$ mm and applied as a uniformly distributed pressure of 0.1 MPa over a $500\times500$ mm square region in the negative $z$-direction.

These visualizations reveal that the stress and displacement fields differ substantially among the generated designs. For example, the maximum von Mises stress occurs near the plate--web junction in some designs, whereas in others it is concentrated in the flanges, despite having nearly identical maximum stress magnitudes. These results further demonstrate that the flow matching model does not merely memorize the designs in the training dataset, but instead learns a distribution over feasible designs, enabling it to generate structurally diverse solutions from different Gaussian initial samples under identical conditioning inputs.

It should be noted that, although the component thickness is extremely small relative to its overall dimensions and cannot be visually resolved in these figures, the simulations still account for three-dimensional stress states. Specifically, shell elements with five integration points through the thickness were employed. Consequently, the stress values on the two surfaces of the same element are not identical. However, these differences are sufficiently small to be visually indistinguishable in the top and underside contour plots. Nevertheless, they affect the visibility of the location of maximum stress from different viewing directions. Hollow diamond markers indicate that the maximum stress location lies on the opposite, occluded surface of the structure.

\begin{table}[htbp]
\centering
\footnotesize
\caption{Denormalized geometric design vectors for the six generated designs in Figure~\ref{fig:Samples_stress} of the main text and Figures~\ref{fig:Samples_stress_underside}--\ref{fig:Samples_displacement_underside}, corresponding to panels (a)--(f) in each figure. All values are expressed in mm and rounded to two decimal places. Gray values indicate stiffener slots that were ultimately deemed unnecessary by the model and driven toward zero, rather than actual structural components. These slots may have taken nonzero values during the generation process.}
\label{tab:case1_design_vectors}

\setlength{\tabcolsep}{3pt}
\begin{tabular}{@{}l *{6}{S[table-format=-4.2]}@{}}
\toprule
{\textbf{Parameter (mm)}} &
{\textbf{(a)}} &
{\textbf{(b)}} &
{\textbf{(c)}} &
{\textbf{(d)}} &
{\textbf{(e)}} &
{\textbf{(f)}} \\
\midrule

Plate thickness
& 19.51 & 14.06 & 14.28 & 13.86 & 16.68 & 15.45 \\

\addlinespace[2pt]
\multicolumn{7}{@{}l}{\textbf{Stiffener slot 1}} \\

Center position ($y$)
& 519.65 & 219.70 & 1030.97 & 229.58 & 1093.63 & 206.86 \\

Web thickness
& 12.37 & 18.06 & 17.47 & 13.20 & 20.00 & 17.02 \\

Web height
& 236.42 & 185.99 & 207.39 & 262.29 & 131.42 & 211.08 \\

Flange thickness
& 12.12 & 11.62 & 12.94 & 10.03 & 19.26 & 14.10 \\

Flange width
& 98.22 & 58.57 & 46.03 & 86.36 & 79.48 & 94.61 \\

\addlinespace[2pt]
\multicolumn{7}{@{}l}{\textbf{Stiffener slot 2}} \\

Center position ($y$)
& 1316.93 & 1046.83 & 1183.11 & 1047.50 & 1348.49 & 791.26 \\

Web thickness
& 9.81 & 15.36 & 17.88 & 10.75 & 16.75 & 19.45 \\

Web height
& 107.51 & 221.30 & 248.66 & 254.34 & 229.12 & 269.12 \\

Flange thickness
& 12.15 & 17.74 & 17.73 & 18.78 & 16.32 & 17.63 \\

Flange width
& 67.12 & 44.24 & 89.61 & 91.19 & 84.31 & 76.27 \\

\addlinespace[2pt]
\multicolumn{7}{@{}l}{\textbf{Stiffener slot 3}} \\

Center position ($y$)
& \padval{-0.73} & 1273.03 & 1640.28 & 1263.42 & 1690.26 & 1594.55 \\

Web thickness
& \padval{-0.01} & 14.95 & 17.96 & 13.86 & 10.88 & 13.63 \\

Web height
& \padval{-0.14} & 147.78 & 278.95 & 210.78 & 134.53 & 126.60 \\

Flange thickness
& \padval{-0.01} & 17.15 & 14.53 & 14.52 & 10.23 & 13.36 \\

Flange width
& \padval{-0.08} & 64.66 & 86.48 & 41.20 & 61.16 & 55.33 \\

\addlinespace[2pt]
\multicolumn{7}{@{}l}{\textbf{Stiffener slot 4}} \\

Center position ($y$)
& \padval{-0.28} & 1476.11 & \padval{-0.24} & 1897.60 & \padval{-0.18} & \padval{-0.52} \\

Web thickness
& \padval{-0.01} & 16.71 & \padval{0.00} & 14.47 & \padval{0.00} & \padval{0.00} \\

Web height
& \padval{-0.07} & 161.33 & \padval{-0.12} & 284.37 & \padval{-0.03} & \padval{-0.02} \\

Flange thickness
& \padval{-0.01} & 11.09 & \padval{-0.01} & 10.79 & \padval{-0.01} & \padval{0.01} \\

Flange width
& \padval{-0.03} & 66.65 & \padval{-0.04} & 81.28 & \padval{0.01} & \padval{0.01} \\

\addlinespace[2pt]
\multicolumn{7}{@{}l}{\textbf{Stiffener slot 5}} \\

Center position ($y$)
& \padval{-0.39} & 1699.41 & \padval{-0.35} & \padval{-0.42} & \padval{-0.01} & \padval{-0.22} \\

Web thickness
& \padval{-0.01} & 12.10 & \padval{0.00} & \padval{-0.01} & \padval{0.00} & \padval{0.00} \\

Web height
& \padval{0.00} & 104.97 & \padval{-0.10} & \padval{-0.08} & \padval{0.02} & \padval{-0.02} \\

Flange thickness
& \padval{-0.01} & 11.13 & \padval{-0.01} & \padval{-0.01} & \padval{0.00} & \padval{0.00} \\

Flange width
& \padval{-0.02} & 59.13 & \padval{-0.03} & \padval{-0.05} & \padval{0.01} & \padval{0.02} \\

\addlinespace[2pt]
\multicolumn{7}{@{}l}{\textbf{Stiffener slot 6}} \\

Center position ($y$)
& \padval{-0.18} & \padval{0.47} & \padval{-1.04} & \padval{-0.54} & \padval{-0.23} & \padval{0.15} \\

Web thickness
& \padval{0.00} & \padval{0.01} & \padval{0.00} & \padval{0.00} & \padval{0.00} & \padval{0.00} \\

Web height
& \padval{-0.02} & \padval{0.09} & \padval{-0.24} & \padval{-0.04} & \padval{0.01} & \padval{0.05} \\

Flange thickness
& \padval{-0.01} & \padval{0.01} & \padval{-0.01} & \padval{0.00} & \padval{0.00} & \padval{0.00} \\

Flange width
& \padval{-0.04} & \padval{0.01} & \padval{0.00} & \padval{-0.02} & \padval{0.02} & \padval{0.00} \\

\bottomrule
\end{tabular}
\end{table}

\subsection{Additional results of Case 2}
\vspace{0.5\baselineskip}

\begin{figure}[htp]
    \centering
    \includegraphics[width=\linewidth]{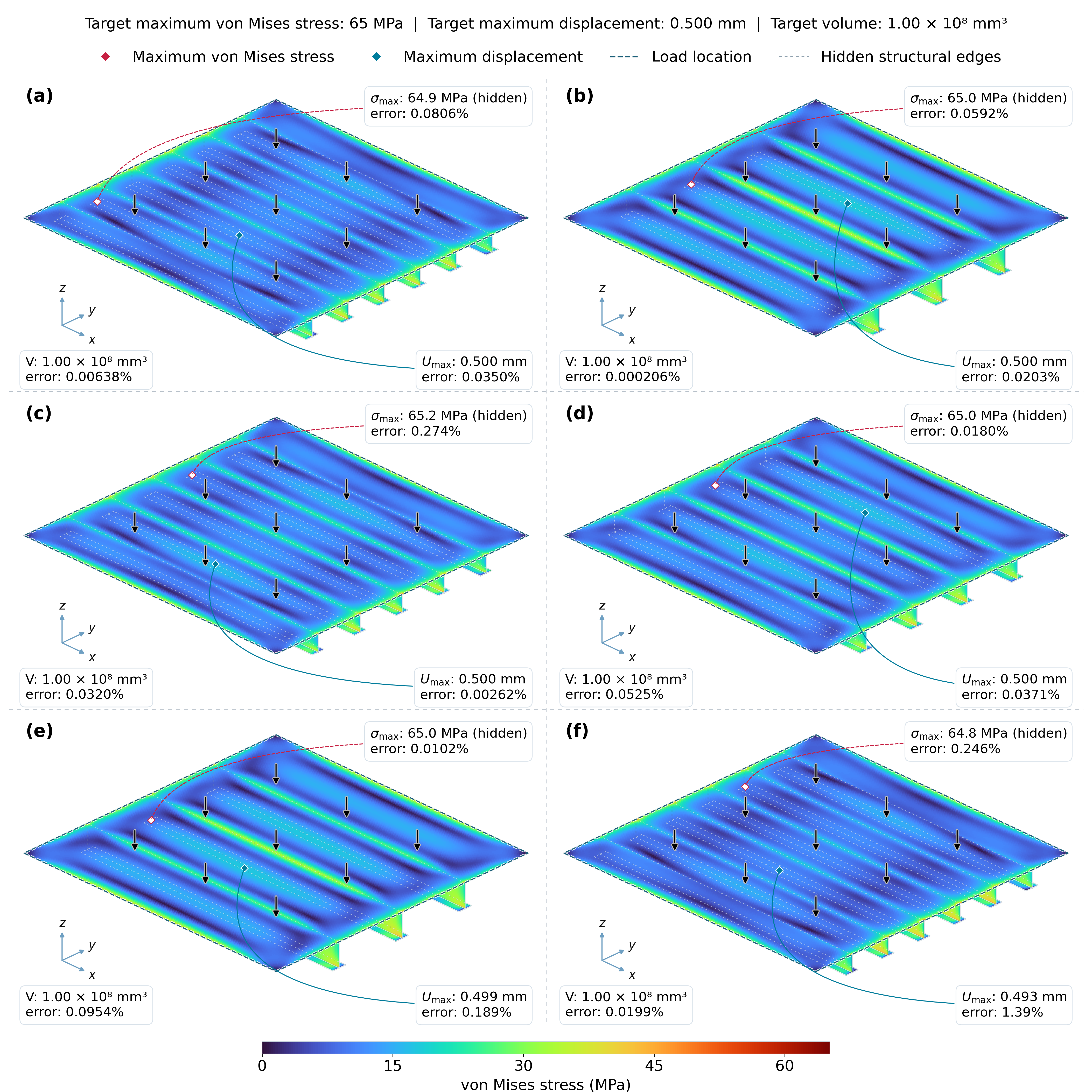}
    \caption{\textbf{von Mises stress viewed from above (Case 2).} \textbf{a}–\textbf{f}, Geometrically diverse designs generated by the flow matching model under identical objectives and loading conditions. Despite variations in component geometries, all designs achieve nearly identical structural performance that closely matches the prescribed targets. Open diamonds identify points hidden from this viewpoint, and fine dashed lines trace hidden structural edges. The dashed patch outline and arrows indicate the location and direction of the applied pressure.}
    \label{fig:Samples_stress_case2}
\end{figure}

\begin{figure}[htp]
    \centering
    \includegraphics[width=\linewidth]{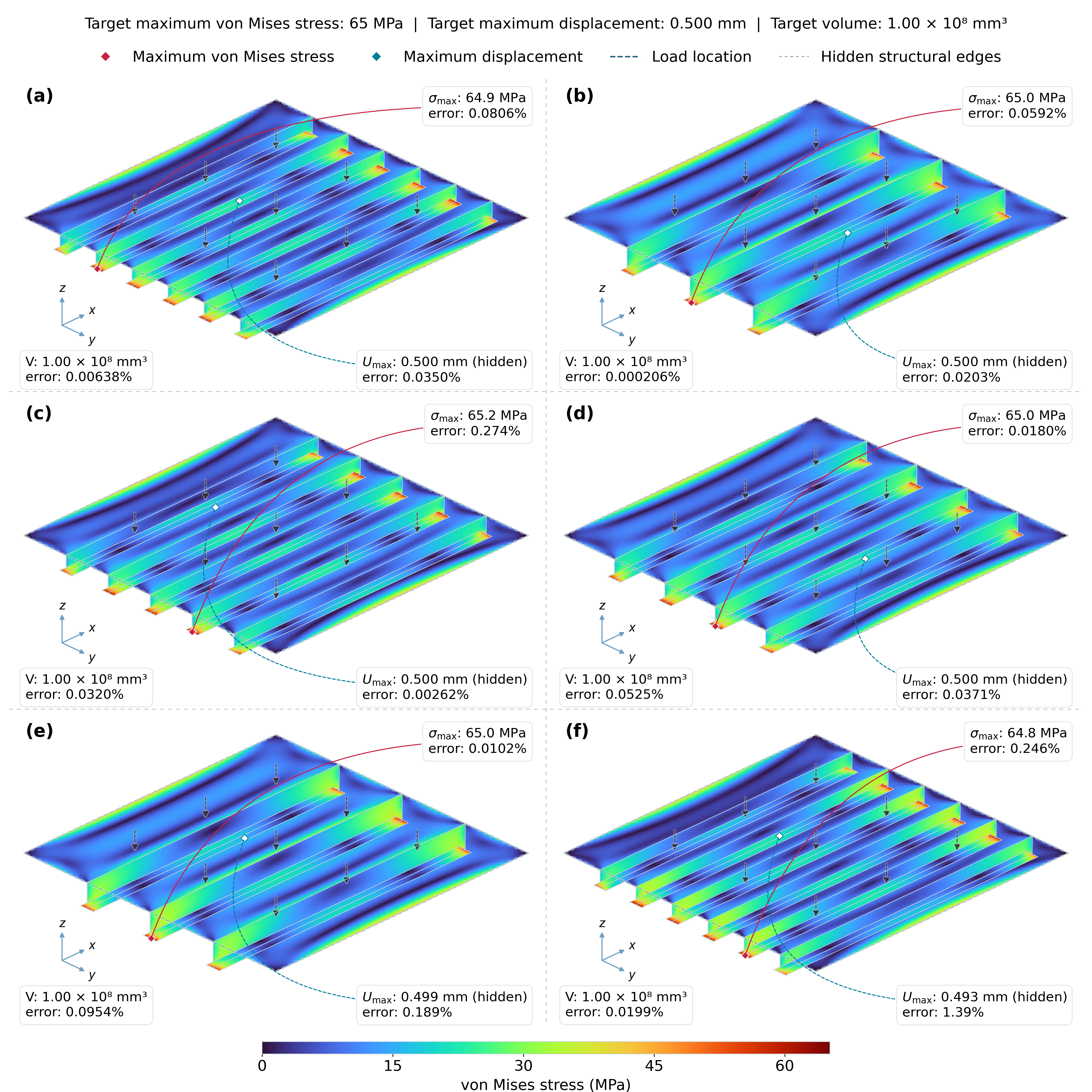}
    \caption{\textbf{von Mises stress viewed from below (Case 2).} Numerically evaluated von Mises stress contours for the same six designs in Figure~\ref{fig:Samples_stress_case2}, shown from below to reveal the stress distribution along the stiffener webs and flanges.}
    \label{fig:Samples_stress_underside_case2}
\end{figure}

\begin{figure}[htp]
    \centering
    \includegraphics[width=\linewidth]{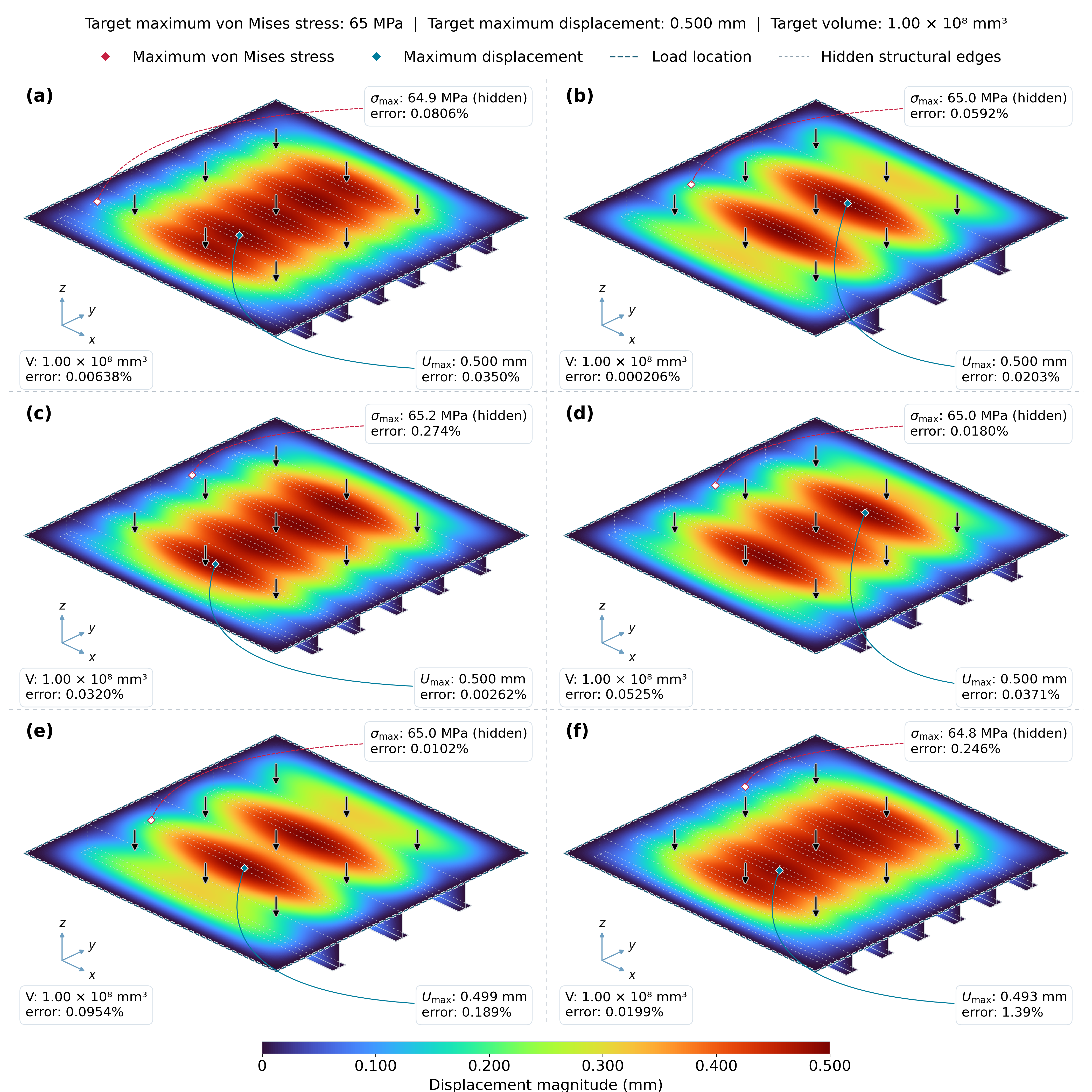}
    \caption{\textbf{Displacement magnitude viewed from above (Case 2).} Numerically evaluated displacement magnitude contours for the six flow matching designs shown in Figure~\ref{fig:Samples_stress_case2}, plotted on their undeformed geometries. The shared color scale gives displacement magnitude in millimetres.}
    \label{fig:Samples_displacement_case2}
\end{figure}

\begin{figure}[htp]
    \centering
    \includegraphics[width=\linewidth]{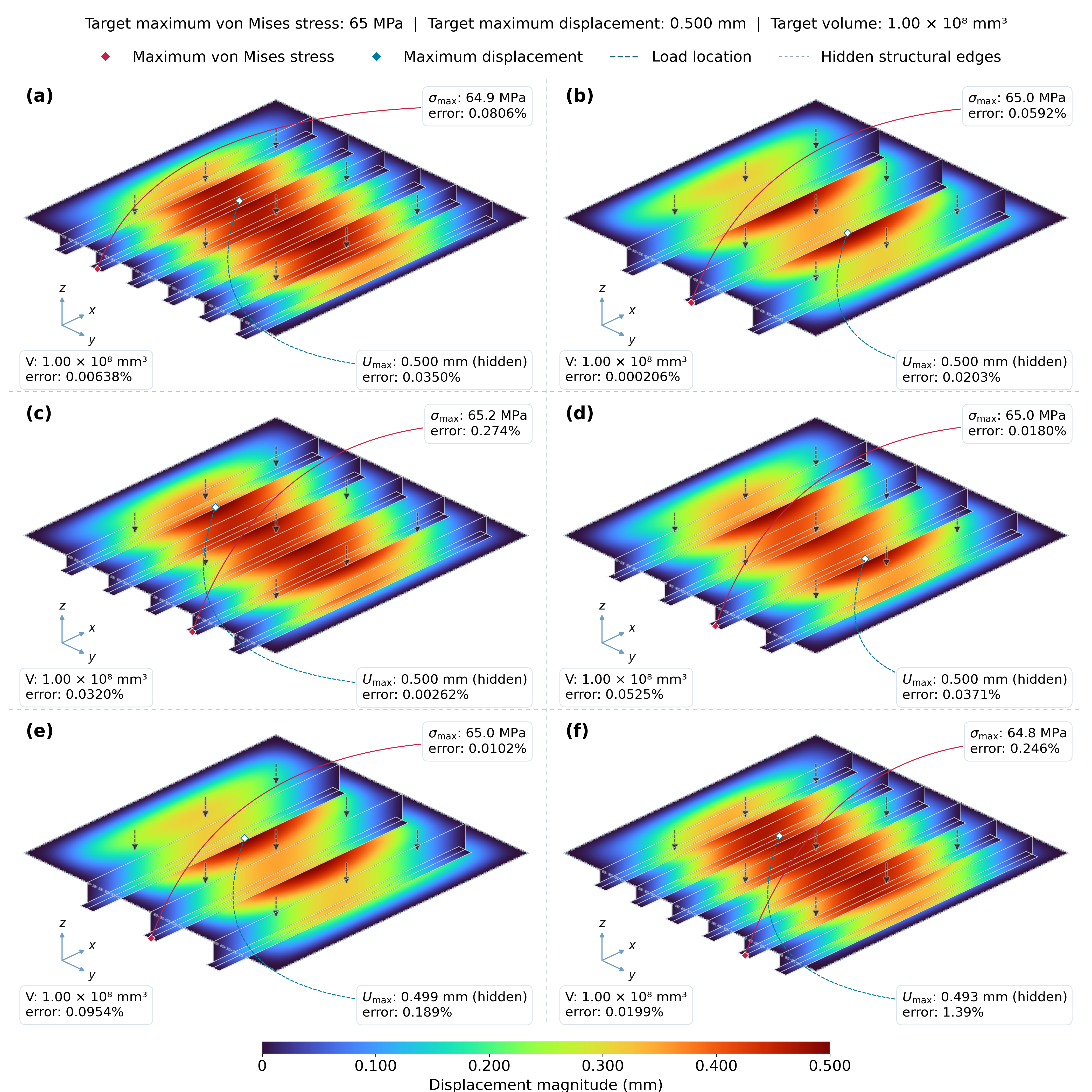}
    \caption{\textbf{Displacement magnitude viewed from below (Case 2).} Numerically evaluated displacement magnitude contours for the same six designs (Figure~\ref{fig:Samples_stress_case2}), shown from below to expose the stiffeners and the adjacent regions.}
    \label{fig:Samples_displacement_underside_case2}
\end{figure}

In this subsection, we present additional results for Case 2 to further demonstrate the performance of the proposed model under this design configuration. Figures~\ref{fig:Samples_stress_case2}, \ref{fig:Samples_stress_underside_case2}, \ref{fig:Samples_displacement_case2}, and \ref{fig:Samples_displacement_underside_case2} show the top and underside views of the von Mises stress contours and displacement magnitude contours, respectively, for designs generated under identical conditioning inputs but with different initial Gaussian noise samples. Table~\ref{tab:case2_design_vectors} presents the denormalized geometric design vectors corresponding to the six designs shown in Figs.~\hyperref[fig:Samples_stress_case2]{\ref*{fig:Samples_stress_case2}a}--\hyperref[fig:Samples_stress_case2]{\ref*{fig:Samples_stress_case2}f}. Under this conditioning input, a uniformly distributed load of 0.095 MPa is applied over the entire plate, acting in the negative $z$-direction. The results reveal substantial geometric diversity among the generated designs, with pronounced differences in the number of stiffeners, web heights, and other geometric parameters. Even among designs that appear visually similar, variations in component dimensions and thicknesses remain evident. These findings demonstrate that the proposed model can generate diverse structural designs even in Case 2, where the design space is relatively constrained.

\clearpage
\begin{table}[htbp]
\centering
\footnotesize
\caption{Denormalized geometric design vectors for the six generated designs in Figures~\ref{fig:Samples_stress_case2}--\ref{fig:Samples_displacement_underside_case2}, corresponding to panels (a)--(f) in each figure. All geometric dimensions are expressed in mm and rounded to two decimal places. The raw stiffener counts are reported to four decimal places before integer rounding. Within each design, all stiffeners share identical geometric parameters.}
\label{tab:case2_design_vectors}

\setlength{\tabcolsep}{3pt}
\begin{tabular}{@{}l *{6}{S[table-format=3.4]}@{}}
\toprule
{\textbf{Parameter (mm)}} &
{\textbf{(a)}} &
{\textbf{(b)}} &
{\textbf{(c)}} &
{\textbf{(d)}} &
{\textbf{(e)}} &
{\textbf{(f)}} \\
\midrule

Plate thickness
& 15.03 & 18.32 & 15.24 & 16.59 & 18.69 & 15.77 \\

Web thickness
& 15.10 & 16.45 & 18.69 & 17.95 & 13.98 & 11.44 \\

Web height
& 109.91 & 162.35 & 113.99 & 128.24 & 165.12 & 113.93 \\

Flange thickness
& 17.88 & 18.82 & 19.73 & 19.84 & 19.31 & 19.26 \\

Flange width
& 93.12 & 94.59 & 90.14 & 96.34 & 98.94 & 91.94 \\

\addlinespace[2pt]
\midrule
Number of stiffeners
& 6.0035 & 3.0018 & 5.0029 & 3.9915 & 2.9974 & 6.0036 \\

\bottomrule
\end{tabular}
\end{table}

\clearpage
{\small
\bibliography{ref}
}
\end{document}